\documentclass[letterpaper]{article} 
\usepackage{aaai2027}  
\usepackage[hyphens]{url}  
\usepackage{graphicx} 
\usepackage{natbib}  
\usepackage{caption} 
\usepackage{algorithm}
\usepackage{algorithmic}

\usepackage{amsmath}
\usepackage{amssymb}
\usepackage{pifont}
\usepackage{newfloat}
\usepackage{listings}
\DeclareCaptionStyle{ruled}{labelfont=normalfont,labelsep=colon,strut=off} 
\floatstyle{ruled}
\newfloat{listing}{tb}{lst}{}
\floatname{listing}{Listing}

\usepackage{booktabs}

\title{Are Textual Priors Discriminative Enough for \\Text-Guided Semi-Supervised Medical Image Segmentation?}

\author{
    Jie Yang\textsuperscript{\rm 1},
    Yongchao Wang\textsuperscript{\rm 2}\corresponding,
    Yunqiu Xu\textsuperscript{\rm 3},
    Junchao Fan\textsuperscript{\rm 2}\corresponding,\\
    Nannan Huang\textsuperscript{\rm 4},
    Yueming Jin\textsuperscript{\rm 3},
    Bin Xiao\textsuperscript{\rm 2,5}
}

\affiliations{
    \textsuperscript{\rm 1}School of Computer Science and Technology,
    Chongqing University of Posts and Telecommunications\\
    \textsuperscript{\rm 2}School of Artificial Intelligence,
    Chongqing University of Posts and Telecommunications\\
    \textsuperscript{\rm 3}Department of Biomedical Engineering,
    National University of Singapore\\
    \textsuperscript{\rm 4}Department of Prosthodontics,
    the Affiliated Stomatological Hospital of Chongqing Medical University\\
    \textsuperscript{\rm 5}Jinan Inspur Data Technology Co., Ltd.\\
    d240201053@stu.cqupt.edu.cn, \{wangyongchao, fanjc, xiaobin\}@cqupt.edu.cn,
    imyunqiuxu@gmail.com,\\
    500945@hospital.cqmu.edu.cn, ymjin@nus.edu.sg
}

\usepackage{xcolor}
\usepackage{tabularx}
\usepackage{array}
\usepackage{multirow}
\usepackage{hhline}
\usepackage{subcaption}

\begin{document}

\maketitle

\begin{abstract}
Textual priors have recently been incorporated into semi-supervised medical image segmentation (SSMIS) to provide complementary semantic guidance for performance boosting. 
Although existing text-guided SSMIS methods design various cross-modal alignment strategies to separate class-specific visual representations, they largely overlook whether the textual priors themselves are sufficiently discriminative. 
We analyze the foreground/background textual priors generated by common text encoders (\textit{e.g.}, CLIP, MedCLIP, and PubMedBERT) and observe that they often exhibit small angular separation, potentially weakening the learning of discriminative visual representations during cross-modal alignment. 
To address this issue, we propose PRISM, a Prior-Refined Inter-modal Semantic Modeling framework with a Discriminative Textual Prior Calibration (DTPC) mechanism. 
DTPC first uses high-level visual features as sample-specific evidence to adjust foreground and background textual priors. 
Then, it jointly optimizes the adjusted priors and visual representations through a discriminative alignment objective that attracts corresponding visual-text pairs and separates non-corresponding ones, while semantic preservation regularization prevents excessive deviation from the original semantics. 
This process yields sample-adaptive and more discriminative textual priors for visual representation learning. 
Extensive experiments on four commonly used benchmarks show that PRISM outperforms existing SSMIS methods. 
Comprehensive analyses across prompt settings, text encoders, and text-guided methods validate the effectiveness of textual prior calibration. 
\end{abstract}

\begin{links}
    \link{Project Page:}{https://1jayyang.github.io/PRISM}
\end{links}

\section{Introduction}
Semi-supervised medical image segmentation (SSMIS) reduces expert annotation costs, but its performance still lags behind that of fully supervised methods. 
To narrow this gap, recent text-guided SSMIS methods~\cite{li2024textmatch,li2024vclipseg,huang2025text,yang2026vibseg} leverage textual priors derived from vision-language models~\cite{radford2021learning,wang2022medclip} as complementary semantic supervision. 
These methods typically encode foreground and background descriptions into textual priors and align visual features with their corresponding priors, thereby enhancing representation learning under limited supervision. 
Despite their notable gains, existing methods primarily focus on improving cross-modal alignment, implicitly assuming that foreground and background textual priors are well separated in the embedding space. 
This raises a fundamental question: \textbf{\textit{Are textual priors discriminative enough for text-guided SSMIS?}}

\begin{figure}[t!]
    \centering
    \includegraphics[width=\columnwidth]{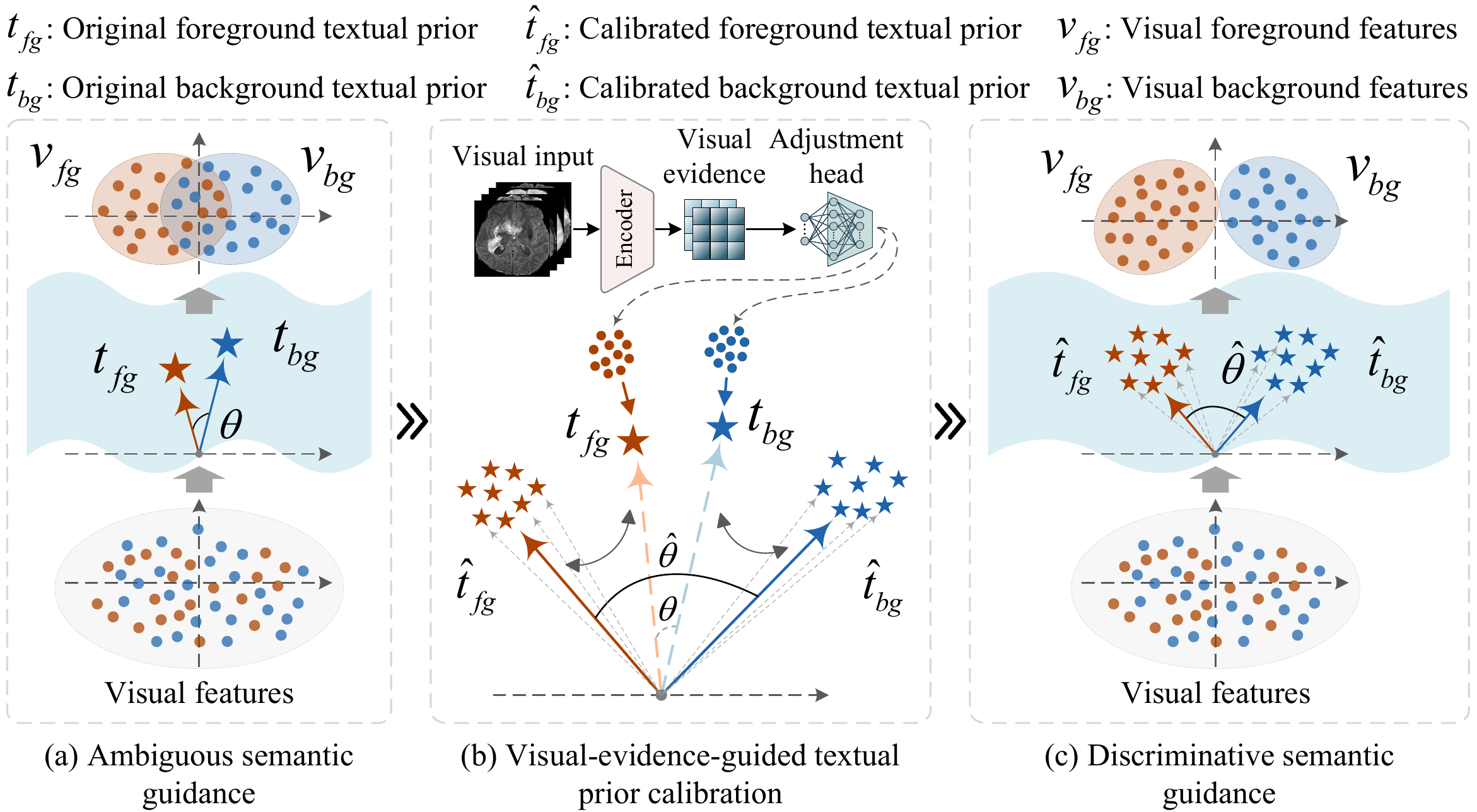}
    \caption{PRISM improves textual prior discriminability and visual foreground--background separation. Existing text-guided SSMIS methods may rely on weakly separated textual priors, leading to ambiguous cross-modal guidance and mixed visual features. PRISM calibrates these priors with sample-specific visual evidence, producing more separated and sample-adaptive priors that provide clearer guidance and yield better foreground-background feature separation.}
    \label{motivation_figure_1}
\end{figure}

To answer this question, we systematically analyze the separation between foreground and background textual priors across various prompt settings and text encoders.
We first quantify the intrinsic separability of foreground and background textual priors using angular distance. 
We then assess their discriminability relative to learned visual prototypes by comparing each prototype's similarity to the corresponding and non-corresponding priors. 
Finally, we visualize textual priors and visual features to examine the potential impact of textual prior ambiguity on visual feature learning.
Our empirical analysis indicates that foreground and background textual priors generated by pretrained text encoders consistently exhibit limited discriminability, yielding ambiguous alignment targets that may steer the corresponding visual features toward similar semantic directions.
Such \textit{textual prior ambiguity} is propagated through cross-modal alignment, resulting in less separable foreground and background representations.

To alleviate the \textit{textual prior ambiguity} issue, we propose PRISM, a Prior-Refined Inter-modal Semantic Modeling framework. 
Rather than directly aligning image-dependent visual representations with the same global textual priors, \textbf{PRISM performs Discriminative Textual Prior Calibration (DTPC), which leverages high-level visual features as sample-specific evidence to adjust foreground/background textual priors}. 
The adjusted priors and visual representations are then jointly optimized through a discriminative alignment objective that pulls matched visual-text pairs while pushing mismatched pairs. 
Moreover, a semantic preservation regularizer is employed to prevent the adjusted priors from deviating excessively from original semantics. 
As shown in Fig.~\ref{motivation_figure_1}, DTPC yields sample-specific and more discriminative textual priors, providing clearer guidance and improving foreground-background separation.

The main contributions of this paper are as follows:

\begin{itemize}
\item We identify an overlooked \textit{textual prior ambiguity} issue in text-guided SSMIS, show that it can hinder discriminative visual representation learning in cross-modal alignment, and propose a novel PRISM framework to address it.

\item PRISM employs DTPC to calibrate textual priors with sample-specific visual evidence and jointly refine the calibrated priors and visual representations via discriminative alignment while preserving the original textual semantics.

\item PRISM obtains state-of-the-art results on four commonly used datasets. Comprehensive ablation studies validate the effectiveness of each component, while further analyses across prompt settings, text encoders, and existing text-guided SSMIS methods demonstrate the generalizability of DTPC.
\end{itemize}

\section{Related Work}
\subsection{Semi-Supervised Medical Image Segmentation}
SSMIS aims to improve segmentation performance by exploiting abundant unlabeled images with limited labeled samples~\cite{yang2027concomp}. Existing methods mainly derive additional supervision from unlabeled data through pseudo-labeling and consistency regularization~\cite{su2024mutual}. Recent studies further improve pseudo-label reliability~\cite{lu2024exploiting}, enforce semantic consistency, or introduce foundation models such as SAM to provide structural priors~\cite{wu2025dual,wang2025balancing,huang2025learnable,li2025stitching}. With the development of vision-language models, textual priors have also been introduced into SSMIS to refine pseudo-labels, strengthen consistency between vision and text, and enhance cross-modal representation learning~\cite{li2024textmatch,li2024vclipseg,huang2025text,pan2025amvlm}. 
However, existing text-guided SSMIS methods focus on cross-modal alignment while overlooking textual prior discriminability, potentially weakening visual representation learning.

\subsection{Prompt Learning in Medical Image Segmentation}
In text-guided medical image segmentation, textual prompts are encoded into semantic priors to guide visual representation learning. Early methods rely on fixed, hand-crafted category descriptions, but their performance can be sensitive to prompt templates~\cite{li2024textmatch,li2024vclipseg}. Prompt learning alleviates this sensitivity by replacing manually designed contexts with learnable continuous tokens~\cite{zhou2022learning,zhou2022conditional}. Recent studies further condition prompts or textual representations on visual context through conditional generation or cross-modal attention~\cite{qu2024vcp,guo2023calip}.  
These approaches mainly improve prompt flexibility and visual adaptability, while providing limited insight into the reliability of the textual priors as semantic references.

\begin{figure}[t!]
    \centering
    \includegraphics[width=\columnwidth]{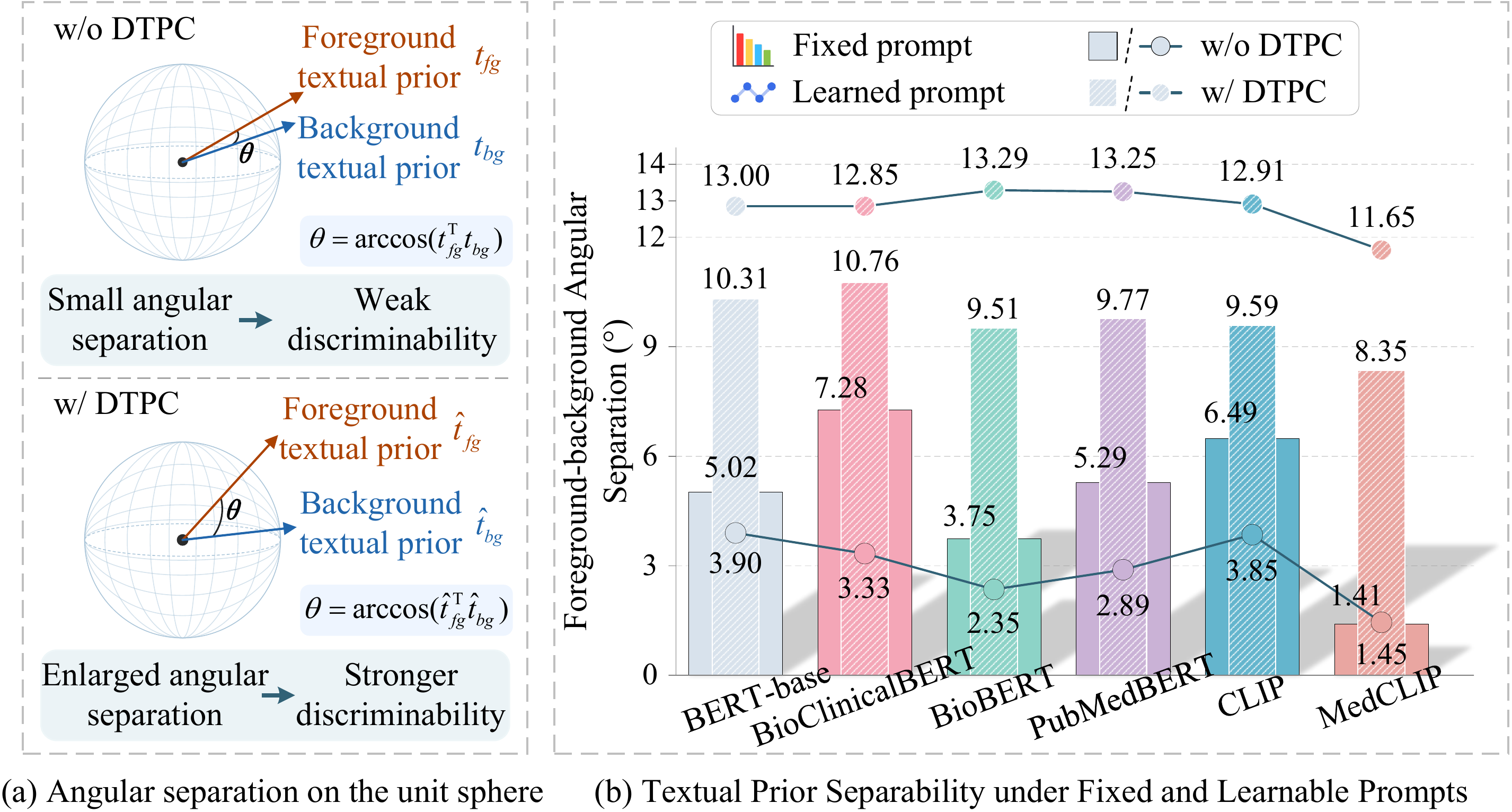}
    \caption{Foreground and background textual priors show limited separability across various settings, while DTPC consistently increases their angular separation.}
    \label{visual_introduction_1}
\end{figure}

\section{Revisiting Textual Priors in SSMIS}

\subsection{Text-Guided SSMIS}

In text-guided SSMIS, the training data consist of a small labeled set $\mathcal{D}^{\mathrm{l}}=\{(x_i^{\mathrm{l}},y_i^{\mathrm{l}})\}_{i=1}^{N_\mathrm{l}}$ and a large unlabeled set $\mathcal{D}^{\mathrm{u}}=\{x_j^{\mathrm{u}}\}_{j=1}^{N_\mathrm{u}}$, where $N_\mathrm{u} \gg N_\mathrm{l}$.
Each sample $x\in\mathbb{R}^{H\times W\times D}$ denotes a 3D medical image, and each labeled sample $x_i^{\mathrm{l}}$ is paired with a binary segmentation mask $y_i^{\mathrm{l}}\in\{0,1\}^{H\times W\times D}$.
A text branch is utilized to provide auxiliary textual priors that facilitate visual learning via cross-modal alignment.
Let $p_c$ denote the text prompt for the foreground/background category $c\in\mathcal{C}=\{\mathrm{fg},\mathrm{bg}\}$. 
The normalized textual prior $t_c$ is generated by a text encoder $\mathcal{T}(\cdot)$ and a projection head $\phi(\cdot)$:
\begin{equation}
t_c
=
\operatorname{Norm}
\left(
\phi\big(\mathcal{T}(p_c)\big)
\right),
\end{equation}
where $\operatorname{Norm}(\cdot)$ denotes $\ell_2$ normalization.

The textual priors are typically used as semantic anchors for cross-modal alignment, guiding foreground/background visual features toward their corresponding priors. 
Prior works implicitly assume that the textual priors are sufficiently separated in the embedding space. 
We notice that neither the pre-trained text encoders nor prompt learning objectives explicitly enforce such separability.
Insufficiently separated textual priors may serve as ambiguous alignment targets and hinder separating foreground-background visual features, which motivates us to investigate two key questions:
\ding{182} \textit{\textbf{Are foreground and background textual priors sufficiently separable?}} and
\ding{183} \textit{\textbf{Does their limited separability weaken the learning of well-separated foreground and background visual representations through cross-modal alignment?}}

\begin{figure}[t!]
    \centering
    \includegraphics[width=\columnwidth]{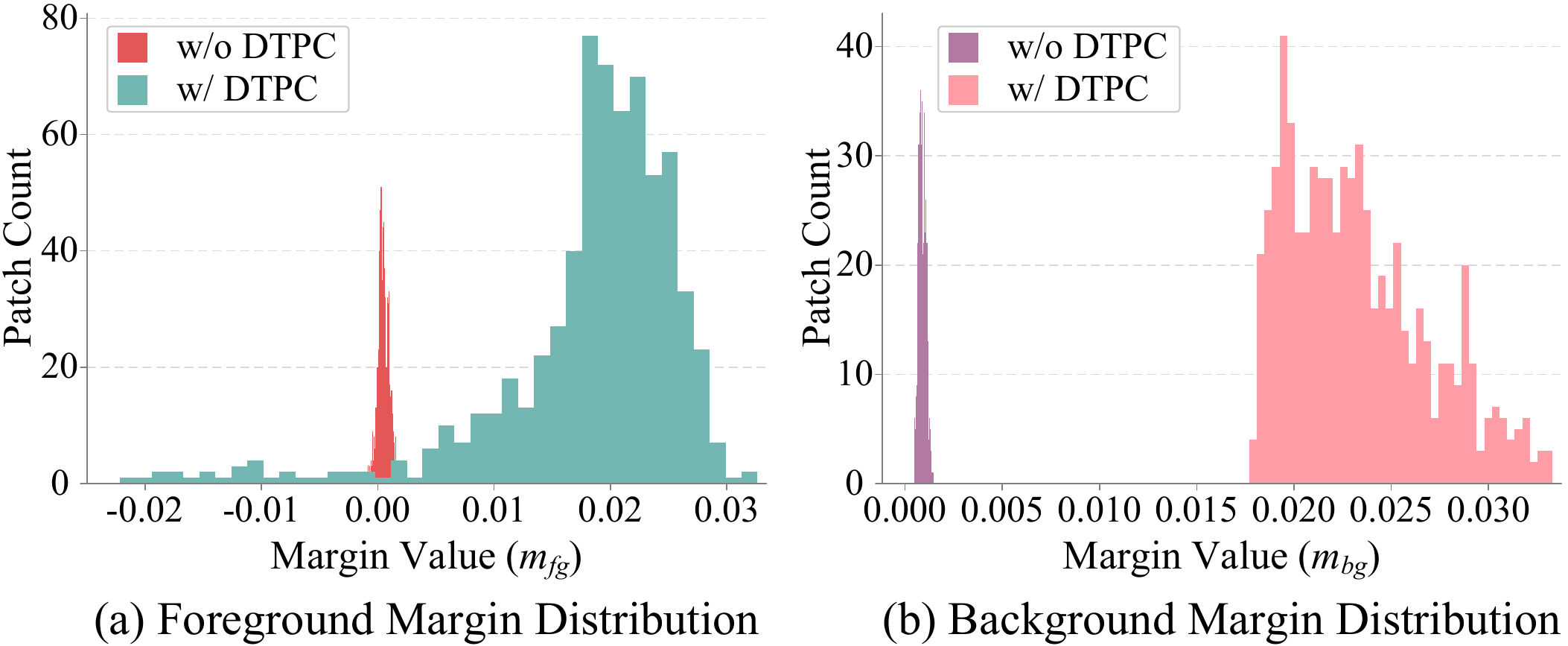}
    \caption{With the original textual priors, the margins concentrate near zero, indicating weak distinction between corresponding and non-corresponding priors relative to visual prototypes. DTPC shifts both distributions toward larger positive values, indicating improved textual prior separability.}
    \label{visual_introduction_2}
\end{figure}

\subsection{Probing Textual Prior Separability}

\paragraph{Angular Separation of Textual Priors.}
To systematically answer the aforementioned questions, we conduct a series of empirical analyses on a held-out validation set.
Specifically, we first assess the intrinsic separation between the foreground and background textual priors using their angular distance:
\begin{equation}
\theta
=
\arccos
\left(
t_{\mathrm{fg}}^{\top}t_{\mathrm{bg}}
\right),
\end{equation}
where a smaller $\theta$ indicates higher similarity and therefore weaker foreground-background discriminability. We compute $\theta$ under fixed and learnable prompt settings with multiple text encoders. As shown in Fig.~\ref{visual_introduction_1}, the foreground and background priors consistently exhibit limited angular separation.
These results answer \ding{182} in the negative: \textbf{foreground and background textual priors remain insufficiently separable across different prompt settings and text encoders.}

\paragraph{Similarity Margin of Cross-Modal Matching.}
Angular separation measures the direct distance between foreground and background textual priors. We further assess their separability relative to learned visual representations by examining whether each visual prototype is more similar to its corresponding prior than to the non-corresponding one. Let $v_{i,c}$ denote the normalized visual prototype for $c\in\mathcal{C}$ of the $i$-th sample. The discriminative margin is defined as
\begin{equation}
m_{i,c}
=
\cos(v_{i,c},t_c)
-
\cos(v_{i,c},t_{\bar{c}}),
\end{equation}
where $t_c$ and $t_{\bar{c}}$ are the corresponding and non-corresponding textual priors, respectively. A large positive margin indicates a clear preference for the corresponding prior, whereas a margin near zero indicates that the two priors are weakly distinguishable relative to the visual prototype. We train a text-guided SSMIS baseline and compute the margins. As shown in Fig.~\ref{visual_introduction_2}, the margins obtained with the original textual priors are concentrated near zero, indicating that foreground and background visual prototypes show only weak preferences for their corresponding priors. 
These results further answer \ding{182} in the negative: \textbf{limited textual prior separability persists when assessed relative to visual representations.}

\begin{figure}[t!]
    \centering
    \includegraphics[width=\columnwidth]{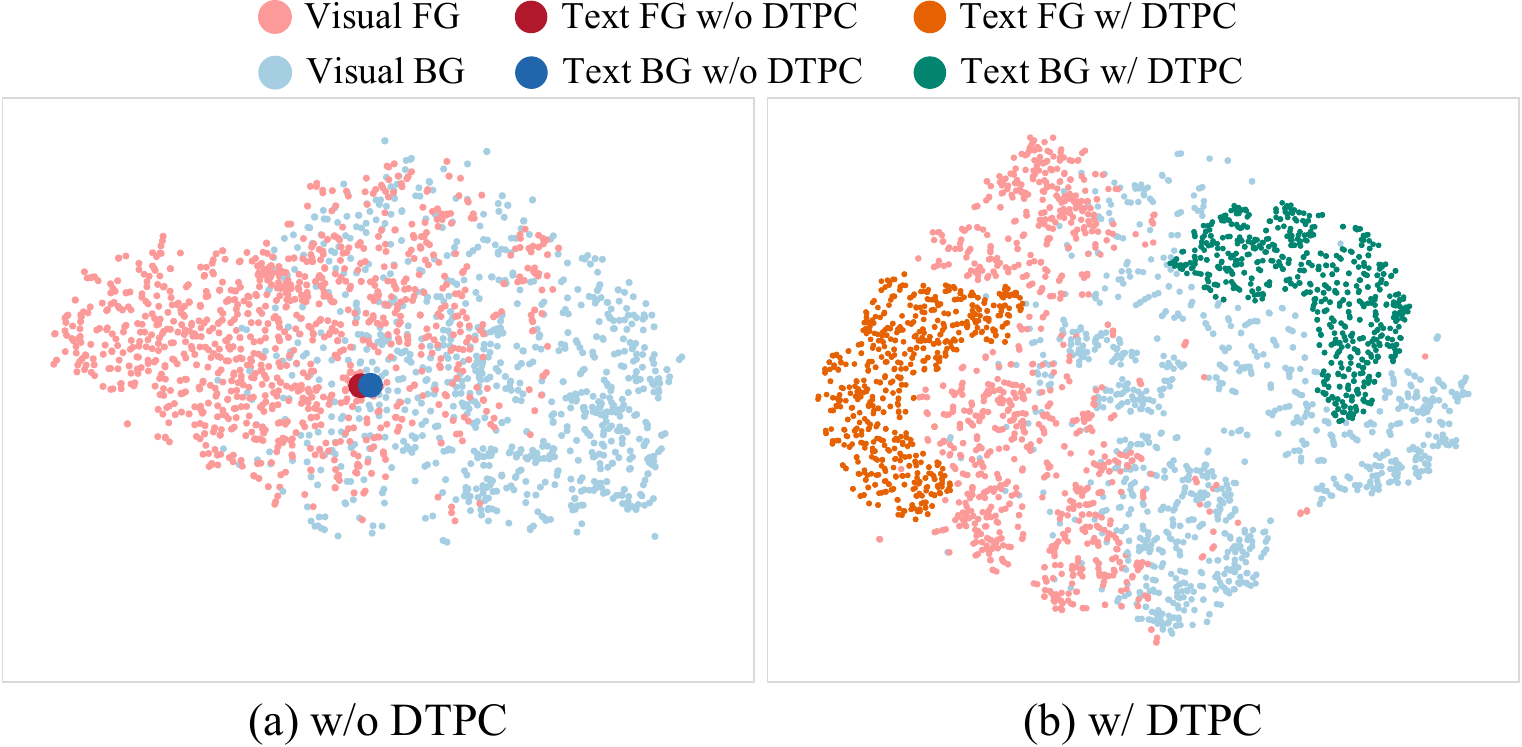}
    \caption{Ambiguous textual priors weaken visual foreground-background separation, while DTPC improves prior discriminability and yields clearer feature separation.}
    \label{visual_introduction_3}
\end{figure}

\paragraph{Visual Impact of Textual Prior Ambiguity.}
The above analyses reveal limited separability between foreground and background textual priors, suggesting potential \textit{textual prior ambiguity} issue. 
To answer \ding{183}, we further investigate whether this ambiguity propagates through cross-modal alignment and affects foreground-background visual separation by visualizing the textual priors and visual features throughout training.
As shown in Fig.~\ref{visual_introduction_3}, the original textual priors remain insufficiently separated, while the corresponding visual features are noticeably mixed.
These results support an affirmative answer to \ding{183}: \textbf{textual prior ambiguity may propagate to visual representations through cross-modal alignment and weaken foreground-background visual separation.}

\begin{figure*}[t]
    \centering
    \includegraphics[width=0.95\textwidth]{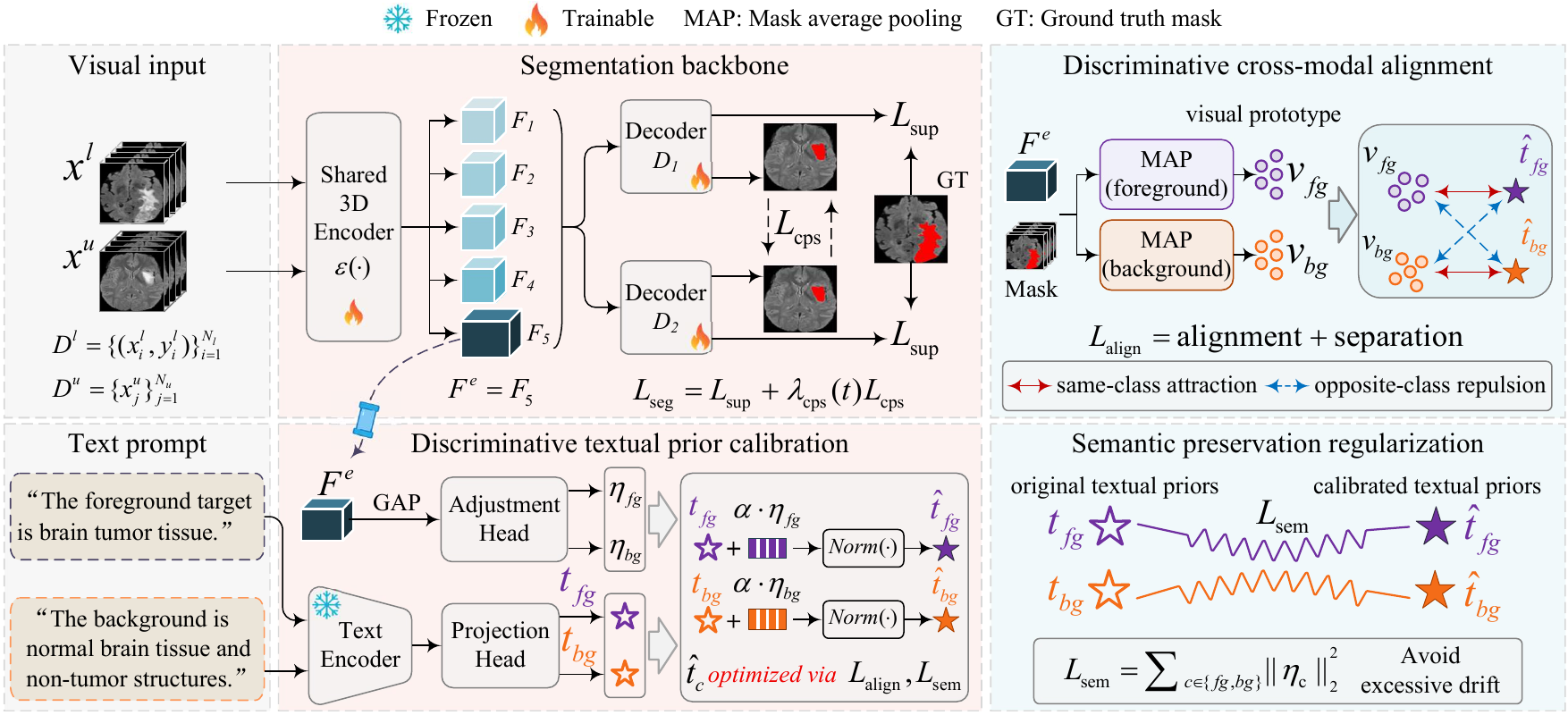}
    \caption{Overview of the proposed PRISM framework. PRISM combines a single-encoder dual-decoder backbone for supervised learning and cross pseudo supervision with DTPC for textual prior calibration. DTPC uses high-level visual evidence to adjust foreground and background priors, then jointly refines the adjusted priors and visual representations through discriminative alignment and semantic preservation regularization.}
    \label{Overview_Architecture}
\end{figure*}

\section{Methodology}
To alleviate the \textit{textual prior ambiguity} issue in text-guided SSMIS,
we propose a novel Prior-Refined Inter-modal Semantic Modeling (PRISM) framework. 
As illustrated in Fig.~\ref{Overview_Architecture}, PRISM comprises a visual branch and a text branch. The visual branch adopts a shared 3D encoder with two segmentation decoders for supervised learning and cross pseudo supervision. The text branch consists of a text encoder and a Discriminative Textual Prior Calibration (DTPC). The text encoder transforms foreground and background descriptions into textual priors, while DTPC uses high-level visual features to adjust these priors and jointly refines them with visual representations through discriminative cross-modal alignment and semantic preservation regularization. 
The following sections detail DTPC and overall training objective.

\subsection{Discriminative Textual Prior Calibration}

\paragraph{Visual Evidence-Guided Prior Adjustment.}
Given an input volume $x$, the shared encoder $\mathcal{E}(\cdot)$ extracts hierarchical visual features $\{F_m\}_{m=1}^{5}=\mathcal{E}(x)$. The deepest feature
$F_5\in\mathbb{R}^{C_{\mathrm{v}}\times H'\times W'\times D'}$
contains compact high-level semantic information, where $C_{\mathrm{v}}$ denotes the visual feature dimension. We use it as sample-specific visual evidence and denote it by $F^{\mathrm{e}}=F_5$.

Using the textual priors $t_c\in\mathbb{R}^{C_{\mathrm{v}}}$ defined above, we first aggregate $F^{\mathrm{e}}$ into a global visual representation $z=\operatorname{GAP}(F^{\mathrm{e}})$, where $z\in\mathbb{R}^{C_{\mathrm{v}}}$ and $\operatorname{GAP}(\cdot)$ denotes global average pooling. A lightweight adjustment head $h(\cdot)$ then generates class-specific adjustment vectors as $[\eta_{\mathrm{fg}},\eta_{\mathrm{bg}}]=h(z)$, where $\eta_{\mathrm{fg}},\eta_{\mathrm{bg}}\in\mathbb{R}^{C_{\mathrm{v}}}$.
For the $i$-th sample, the visually adjusted textual prior of class $c$ is defined as
\begin{equation}
\hat{t}_{i,c}
=
\operatorname{Norm}
\left(
t_c+\alpha\eta_{i,c}
\right),
\end{equation}
where $\alpha$ controls the adjustment strength. The original prior $t_c$ preserves the category semantics, while $\eta_{i,c}$ introduces a sample-specific visual adjustment. The resulting prior $\hat{t}_{i,c}$ is further optimized through discriminative cross-modal alignment and semantic preservation regularization.

\paragraph{Discriminative Cross-Modal Alignment.}
To jointly optimize the visually adjusted textual priors and visual representations, we construct class-specific visual prototypes for labeled and unlabeled samples and optimize them using a discriminative alignment objective.

For labeled samples, the ground-truth masks are downsampled to the spatial resolution of $F^{\mathrm{e}}$. Let
$M_{i,c}^{\mathrm{l}}\in\{0,1\}^{H'\times W'\times D'}$
denote the downsampled binary mask of class $c$ for the $i$-th labeled sample. The corresponding visual prototype is obtained by masked average pooling:
\begin{equation}
v_{i,c}^{\mathrm{l}}
=
\operatorname{Norm}
\left(
\frac{
\sum_{n\in\Omega}
M_{i,c,n}^{\mathrm{l}}F_{i,n}^{\mathrm{e,l}}
}{
\sum_{n\in\Omega}
M_{i,c,n}^{\mathrm{l}}+\epsilon
}
\right),
\end{equation}
where $n$ indexes spatial locations, $\Omega$ denotes the spatial domain of $F^{\mathrm{e}}$, and $\epsilon$ is a small constant for numerical stability.

For unlabeled samples, the two decoders produce prediction logits $P_1^{\mathrm{u}}$ and $P_2^{\mathrm{u}}$, with corresponding softmax probability maps $Q_1^{\mathrm{u}}$ and $Q_2^{\mathrm{u}}$. After resizing them to the spatial resolution of $F^{\mathrm{e,u}}$, we obtain the averaged probability map:
\begin{equation}
Q^{\mathrm{u}}
=
\frac{1}{2}
\left[
\operatorname{Down}(Q_1^{\mathrm{u}})
+
\operatorname{Down}(Q_2^{\mathrm{u}})
\right],
\end{equation}
where $\operatorname{Down}(\cdot)$ denotes spatial downsampling. The soft visual prototype of class $c$ is then computed as
\begin{equation}
v_{i,c}^{\mathrm{u}}
=
\operatorname{Norm}
\left(
\frac{
\sum_{n\in\Omega}
Q_{i,c,n}^{\mathrm{u}}F_{i,n}^{\mathrm{e,u}}
}{
\sum_{n\in\Omega}
Q_{i,c,n}^{\mathrm{u}}+\epsilon
}
\right).
\end{equation}

The adjusted textual priors and visual prototypes are jointly optimized through a discriminative alignment loss. For $s\in\{\mathrm{l,u}\}$, the loss is defined as
\begin{equation}
\begin{aligned}
\mathcal{L}_{\mathrm{align}}^{s}
&=
\frac{1}{|\mathcal{C}|}
\sum_{c\in\mathcal{C}}
\Big\{
1-\cos(v_{i,c}^{s},\hat{t}_{i,c})
\\
&\!+
\lambda_{\mathrm{sep}}
\max\!\left(
0,\gamma
-\cos(v_{i,c}^{s},\hat{t}_{i,c})
+\cos(v_{i,c}^{s},\hat{t}_{i,\bar{c}})
\right)
\Big\}.
\end{aligned}
\end{equation}
where $\cos(\cdot,\cdot)$ denotes cosine similarity between normalized representations, and $\bar{c}$ denotes the opposite class of $c$. The margin $\gamma$ specifies the desired similarity difference, while $\lambda_{\mathrm{sep}}$ controls the contribution of the separation term.

\begin{table*}[t]
\centering
\small
\setlength{\tabcolsep}{2pt}
\begin{tabular*}{\textwidth}{
@{\extracolsep{\fill}}l
@{\hspace{5pt}\vrule\hspace{5pt}}cccc
@{\hspace{5pt}\vrule\hspace{5pt}}cccc
@{\hspace{5pt}\vrule\hspace{5pt}}cccc
@{\hspace{5pt}\vrule\hspace{5pt}}cccc@{}
}
\toprule
\multicolumn{1}{@{}l@{\hspace{5pt}\vrule\hspace{5pt}}}{}
& \multicolumn{4}{c@{\hspace{5pt}\vrule\hspace{5pt}}}{\textbf{BraTS2019 (25/250)}}
& \multicolumn{4}{c@{\hspace{5pt}\vrule\hspace{5pt}}}{\textbf{LA (7/70)}}
& \multicolumn{4}{c@{\hspace{5pt}\vrule\hspace{5pt}}}{\textbf{LiTS2017 (10/100)}}
& \multicolumn{4}{c}{\textbf{Pancreas-NIH (14/70)}} \\
\cmidrule(l{0pt}r{12pt}){2-5}
\cmidrule(l{0pt}r{12pt}){6-9}
\cmidrule(l{0pt}r{12pt}){10-13}
\cmidrule(l{0pt}r{7.5pt}){14-17}
\textbf{Method}
& \textbf{Dice} & \textbf{Jacc.} & \textbf{95HD} & \textbf{ASD}
& \textbf{Dice} & \textbf{Jacc.} & \textbf{95HD} & \textbf{ASD}
& \textbf{Dice} & \textbf{Jacc.} & \textbf{95HD} & \textbf{ASD}
& \textbf{Dice} & \textbf{Jacc.} & \textbf{95HD} & \textbf{ASD} \\
\midrule
nnU-Net$^\dagger$
& 90.30 & 83.05 & 5.953 & 0.905
& 92.52 & 84.16 & 3.254 & 0.533
& 97.74 & 93.80 & 1.902 & 0.508
& 85.34 & 74.66 & 3.533 & 1.028 \\
3D U-Net$^\dagger$
& 89.06 & 80.14 & 8.700 & 1.980
& 88.75 & 79.94 & 12.47 & 3.278
& 96.54 & 91.27 & 2.201 & 0.573
& 83.69 & 71.62 & 4.050 & 1.332 \\
\midrule
MCF
& 80.82 & 71.03 & 13.15 & 3.714
& 87.30 & 78.00 & 9.261 & 2.821
& 94.29 & 89.22 & 5.999 & 1.441
& 78.27 & 64.78 & 9.956 & 3.704 \\
BCP
& 80.03 & 69.83 & 11.58 & 2.953
& 87.35 & 78.04 & 9.632 & 2.459
& 94.19 & 89.19 & 6.615 & 1.746
& 80.54 & 67.61 & 6.282 & 1.723 \\
PMT
& 76.54 & 66.59 & 11.67 & 2.872
& 86.30 & 76.67 & 8.188 & 2.343
& 93.66 & 88.27 & 6.142 & 1.666
& 79.03 & 65.57 & 6.425 & 1.842 \\
VCLIPSeg
& 80.79 & 70.27 & 14.94 & 4.114
& 88.49 & 79.68 & 7.829 & 1.823
& 91.51 & 84.62 & 7.901 & 2.357
& 79.59 & 66.57 & 9.435 & 3.645 \\
MLRP
& 81.37 & 71.94 & 16.28 & 4.230
& 85.99 & 76.10 & 10.35 & 2.169
& 92.62 & 86.64 & 6.552 & 1.659
& 79.63 & 66.73 & 9.500 & 3.920 \\
CML
& 81.51 & 71.51 & 10.66 & 2.908
& 87.51 & 78.20 & 9.006 & 2.286
& 93.53 & 88.16 & 7.748 & 2.076
& 80.18 & 67.00 & 5.835 & 1.808 \\
UnCo
& 80.96 & 70.81 & 10.69 & 2.679
& 89.09 & \underline{80.41} & 8.102 & 1.994
& 94.76 & 90.08 & 6.326 & 1.896
& 80.37 & 67.38 & \underline{5.435} & 1.509 \\
Text-SemiSeg
& 82.59 & 72.38 & 10.98 & 2.379
& 87.03 & 77.31 & 9.695 & 2.357
& 94.91 & 90.42 & 3.895 & 1.091
& 80.14 & 67.18 & 6.324 & \underline{1.296} \\
SFR
& 83.09 & 73.30 & \underline{10.14} & 2.580
& 85.03 & 74.22 & 11.53 & 2.304
& \underline{94.97} & \underline{90.77} & 4.887 & 1.272
& 80.53 & 67.69 & 6.995 & 2.557 \\
PICK
& \underline{84.73} & \underline{74.96} & 12.81 & 3.814
& 86.43 & 77.54 & 10.54 & 2.916
& 93.48 & 88.00 & 7.103 & 2.916
& \underline{80.83} & \underline{68.12} & 7.244 & 2.137 \\
DualFete
& 82.72 & 72.84 & 10.59 & \underline{2.069}
& \underline{89.28} & 80.02 & \underline{6.873} & \underline{1.558}
& 94.72 & 90.14 & \underline{3.410} & \underline{1.067}
& 80.51 & 67.62 & 6.195 & 1.459 \\
CPP
& 81.13 & 70.32 & 13.90 & 4.135
& 85.10 & 75.87 & 10.66 & 2.232
& 92.72 & 88.79 & 5.385 & 1.986
& 78.44 & 66.89 & 6.412 & 1.996 \\
\midrule
PRISM (ours)
& \textbf{85.36} & \textbf{76.16} & \textbf{9.820} & \textbf{1.495}
& \textbf{90.33} & \textbf{81.69} & \textbf{5.852} & \textbf{1.085}
& \textbf{95.58} & \textbf{91.59} & \textbf{2.973} & \textbf{0.827}
& \textbf{82.43} & \textbf{70.28} & \textbf{4.752} & \textbf{1.161} \\
\bottomrule
\end{tabular*}
\caption{Quantitative comparison on four benchmarks.
Parentheses indicate labeled/total training samples for
semi-supervised methods.
$\dagger$ denotes fully supervised methods.
Higher Dice and Jaccard (Jacc.) and lower 95HD and ASD are better.
The best and second-best semi-supervised results are
highlighted in \textbf{bold} and \underline{underlined}, respectively.}
\label{main_results}
\end{table*}

The first term attracts each visual prototype toward its corresponding adjusted textual prior. The second term encourages its similarity to the corresponding prior to exceed that to the non-corresponding prior by at least $\gamma$. Through this joint optimization, the adjusted textual priors provide more discriminative class-specific guidance and improve foreground-background visual separation.

\paragraph{Semantic Preservation Regularization.}
Unconstrained adjustment may cause textual priors to deviate excessively from their original semantics. We therefore constrain the magnitude of the adjustment vectors:
\begin{equation}
\mathcal{L}_{\mathrm{sem}}
=
\sum_{c\in\mathcal{C}}
\left\|\eta_{i,c}\right\|_{2}^{2}.
\end{equation}
This regularizer limits excessive semantic deviation while retaining sufficient flexibility for sample-specific adjustment. 

The overall DTPC objective is defined as
\begin{equation}
\mathcal{L}_{\mathrm{DTPC}}
=
\sum_{s\in\{\mathrm{l,u}\}}
\lambda_s
\mathcal{L}_{\mathrm{align}}^{s}
+
\lambda_{\mathrm{sem}}
\mathcal{L}_{\mathrm{sem}},
\end{equation}
where $\lambda_s$ and $\lambda_{\mathrm{sem}}$ weight the discriminative alignment loss and semantic preservation regularizer, respectively. By jointly optimizing the adjusted textual priors and visual representations while constraining the magnitude of textual adjustment, DTPC produces more discriminative sample-specific textual priors, which provide clearer semantic guidance and ultimately enhance the separation between foreground and background visual representations.

\subsection{Overall Training Objective}

The two decoders produce segmentation logits
$P_r=\mathcal{D}_r(\{F_m\}_{m=1}^{5})$ and probability maps
$Q_r=\operatorname{Softmax}(P_r)$, where $r\in\{1,2\}$. For labeled samples, both decoders are optimized using cross-entropy and Dice losses:
\begin{equation}
\mathcal{L}_{\mathrm{sup}}
=
\frac{1}{2}
\sum_{r=1}^{2}
\left[
\mathcal{L}_{\mathrm{ce}}(P_r^{\mathrm{l}},y^{\mathrm{l}})
+
\mathcal{L}_{\mathrm{dice}}(Q_r^{\mathrm{l}},y^{\mathrm{l}})
\right].
\end{equation}
For unlabeled samples, each decoder is supervised by the pseudo label generated by the other decoder. Let
$\hat{y}_{r}^{\mathrm{u}}=\operatorname*{argmax}Q_{r,c}^{\mathrm{u}}$.
The cross pseudo-supervision loss is
\begin{equation}
\mathcal{L}_{\mathrm{cps}}
=
\mathcal{L}_{\mathrm{ce}}(P_1^{\mathrm{u}},\hat{y}_2^{\mathrm{u}})
+
\mathcal{L}_{\mathrm{ce}}(P_2^{\mathrm{u}},\hat{y}_1^{\mathrm{u}}).
\end{equation}

The overall training objective combines supervised segmentation, cross pseudo supervision, and DTPC:
\begin{equation}
\mathcal{L}
=
\mathcal{L}_{\mathrm{sup}}
+
\lambda_{\mathrm{cps}}\mathcal{L}_{\mathrm{cps}}
+
\mathcal{L}_{\mathrm{DTPC}},
\end{equation}
where $\lambda_{\mathrm{cps}}$ is gradually increased using a ramp-up schedule.

\section{Experiments}

\subsection{Experimental Setup}
\paragraph{Datasets and Metrics.}
We evaluate PRISM on four challenging medical image segmentation benchmarks: BraTS2019~\cite{menze2014multimodal,bakas2017advancing,bakas2018identifying}, LA~\cite{xiong2021global}, LiTS2017~\cite{bilic2023liver}, and Pancreas-NIH~\cite{roth2015deeporgan}. For BraTS2019 and LA, we use 250 and 70 scans for training, and 85 and 30 scans for evaluation, respectively. For LiTS2017, since annotations are released only for the training subset, we randomly select 100 scans for training and 31 scans for evaluation. For Pancreas-NIH, following common practice~\cite{zeng2025uncertainty}, we use 70 scans for training and 10 scans for evaluation after removing duplicates.
Following common practice, we report the Dice, Jaccard, 95HD and ASD performance of each model.

\paragraph{Implementation Details.}
All experiments are conducted on an NVIDIA A6000 GPU. For fair comparison, all methods are trained for 6,000 iterations using SGD with an initial learning rate of 0.01, momentum of 0.9, weight decay of $10^{-4}$, and batch size of 4, including two labeled and two unlabeled samples. Input volumes are cropped to $96\times96\times96$ for BraTS2019 and Pancreas-NIH, $112\times112\times80$ for LA, and $96\times96\times64$ for LiTS2017. The hyperparameters $\alpha$, $\gamma$, $\lambda_{\mathrm{sep}}$, $\lambda_{\mathrm{sem}}$, and $\lambda_s$ are empirically set to $0.08$, $0.01$, $0.05$, $10^{-4}$, and $0.01$, respectively.

\subsection{Comparison with State-of-the-Art Methods}
\begin{figure}[t!]
    \centering
    \includegraphics[width=\columnwidth]{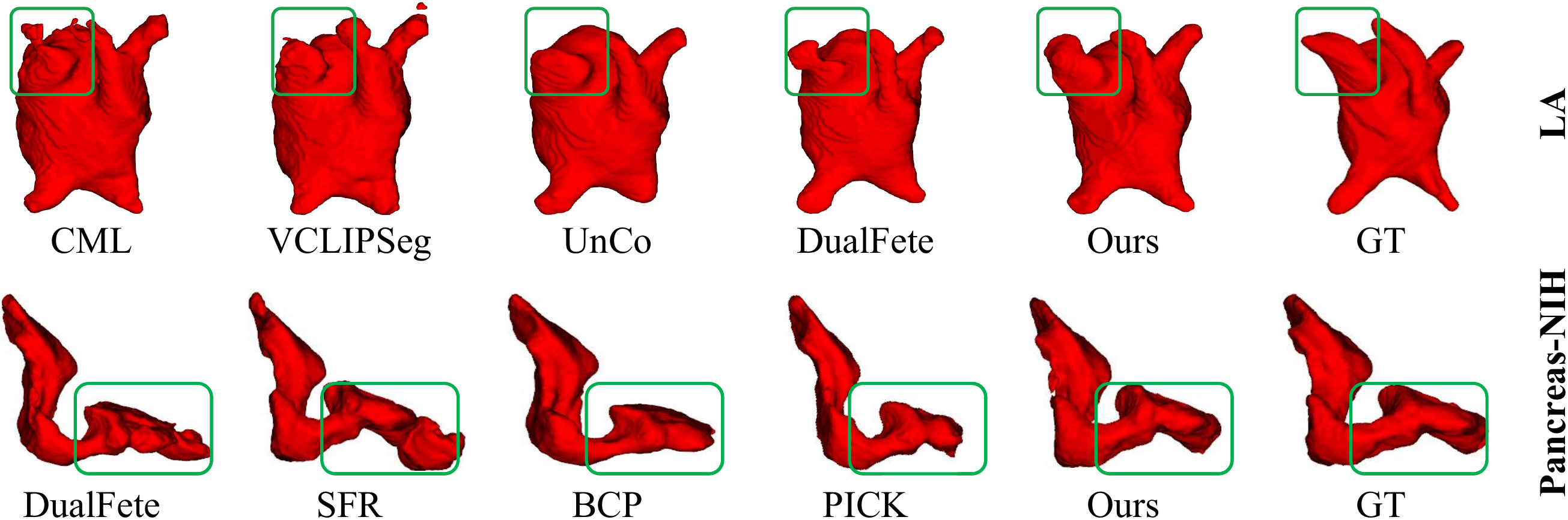}
    \caption{Qualitative comparison of the top five methods ranked by Dice score on LA and Pancreas-NIH.}
    \label{visual_comparison_all}
\end{figure}

We compare PRISM with fully supervised baselines nnU-Net~\cite{isensee2021nnu} and 3D U-Net~\cite{cciccek20163d}, state-of-the-art SSMIS methods including MCF~\cite{wang2023mcf}, BCP~\cite{bai2023bidirectional}, PMT~\cite{gao2024pmt}, MLRP~\cite{su2024mutual}, CML~\cite{wu2024cross}, UnCo~\cite{zeng2025uncertainty}, PICK~\cite{zeng2025pick}, DualFete~\cite{yi2026dualfete}, and CPP~\cite{fang2026common}, text-guided approaches VCLIPSeg~\cite{li2024vclipseg} and Text-SemiSeg~\cite{huang2025text}, and the SAM-based method SFR~\cite{li2025stitching}. As shown in Table~\ref{main_results}, PRISM achieves the best results across all metrics among semi-supervised methods, with notable gains on LA and Pancreas-NIH. It also obtains the lowest 95HD and ASD, indicating more accurate boundaries and better surface consistency. The qualitative results in Fig.~\ref{visual_comparison_all} further show that PRISM produces more complete target regions and more accurate anatomical boundaries, especially for irregular structures. These results demonstrate the effectiveness of PRISM across anatomical targets and imaging modalities under limited supervision.

\begin{table}[t!]
\centering
\small
\setlength{\tabcolsep}{7.5pt}
\begin{tabular}{cc|cccc}
\toprule
 \textbf{Text} & \textbf{DTPC} & \textbf{Dice$\uparrow$} & \textbf{Jaccard$\uparrow$} & \textbf{95HD$\downarrow$} & \textbf{ASD$\downarrow$} \\
\midrule
$\checkmark$  & $\checkmark$  & \textbf{85.36} & \textbf{76.16} & \textbf{9.820} & \textbf{1.495} \\
$\checkmark$  & $\times$      & 84.52 & 75.15 & 10.55 & 1.550 \\
$\times$      & $\times$      & 82.88 & 73.64 & 11.86 & 2.876 \\
\bottomrule
\end{tabular}%
\caption{Component ablation of PRISM on BraTS2019 under the 10\% labeled setting. Text denotes the use of textual priors.}
\label{module_ablation}
\end{table}

\subsection{Ablation Studies}

\begin{figure}[t!]
    \centering
    \includegraphics[width=\columnwidth]{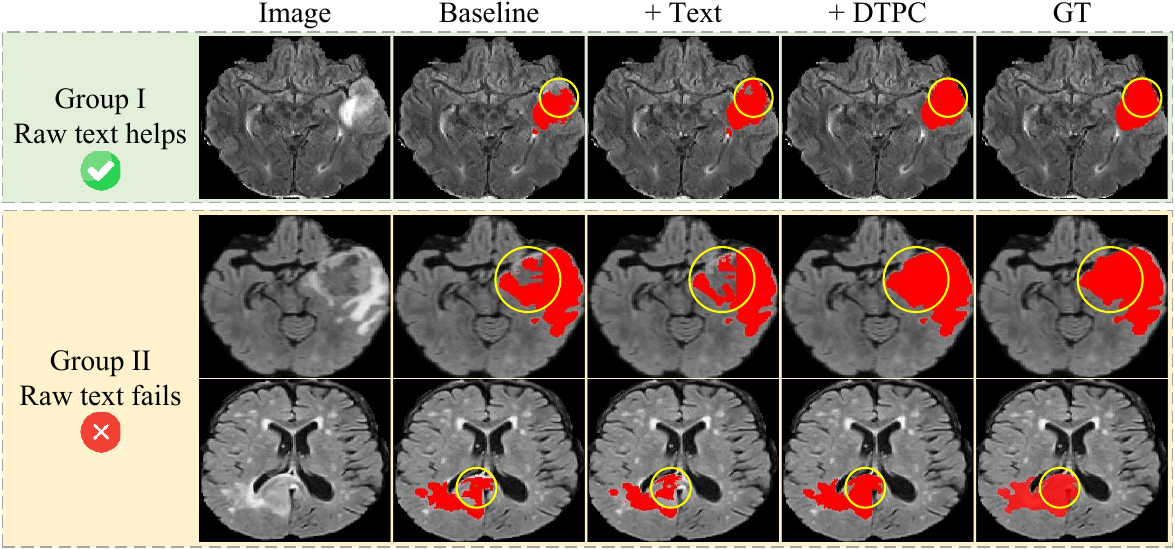}
    \caption{Qualitative comparison of original and DTPC-calibrated textual priors. Original priors generally improve segmentation but may cause errors in challenging cases, whereas DTPC yields more reliable predictions.}
    \label{ablation_brain_tumor}
\end{figure}

\paragraph{Component Ablation of PRISM.}
Table~\ref{module_ablation} shows that introducing textual priors improves segmentation performance, confirming the benefit of semantic guidance under limited annotation. Incorporating DTPC further improves both overlap- and distance-based metrics, demonstrating more effective use of textual priors for visual representation learning. The qualitative results in Fig.~\ref{ablation_brain_tumor} provide further insight. For cases in group I, the original textual priors improve segmentation by providing useful semantic guidance. For the more challenging cases in group II, however, direct textual guidance may introduce segmentation errors due to confusing background structures. DTPC mitigates these failures and produces more complete predictions by calibrating the textual priors with sample-specific visual evidence.

\begin{table}[t!]
\centering
\footnotesize
\setlength{\tabcolsep}{2.75pt}
\begin{tabular}{cccc|cccc}
\toprule
\boldmath{$\mathcal{L}_{\mathrm{sup}}$}
& \boldmath{$\mathcal{L}_{\mathrm{cps}}$}
& \boldmath{$\mathcal{L}_{\mathrm{align}}$}
& \boldmath{$\mathcal{L}_{\mathrm{sem}}$}
& \textbf{Dice$\uparrow$}
& \textbf{Jaccard$\uparrow$}
& \textbf{95HD$\downarrow$}
& \textbf{ASD$\downarrow$} \\
\midrule
$\checkmark$ & $\checkmark$ & $\checkmark$ & $\checkmark$
& \textbf{85.36} & \textbf{76.16} & \textbf{9.820} & \textbf{1.495} \\

$\checkmark$ & $\checkmark$ & $\times$ & $\checkmark$
& 82.88 & 73.64 & 11.86 & 2.876 \\

$\checkmark$ & $\checkmark$ & $\checkmark$ & $\times$
& 82.69 & 73.22 & 12.14 & 3.112 \\

$\checkmark$ & $\checkmark$ & $\times$ & $\times$
& 82.88 & 73.64 & 11.86 & 2.876 \\

$\checkmark$ & $\times$ & $\times$ & $\times$
& 80.16 & 70.07 & 14.68 & 4.586 \\
\bottomrule
\end{tabular}%
\caption{Ablation analysis of different loss terms on BraTS2019 under the 10\% labeled setting.}
\label{loss_ablation}
\end{table}

\paragraph{Ablation on Loss Functions.}
Table~\ref{loss_ablation} reports the ablation results of different loss terms. Using only $\mathcal{L}_{\mathrm{sup}}$ yields the worst performance because unlabeled data are not utilized. Adding $\mathcal{L}_{\mathrm{cps}}$ improves performance through mutual supervision between the two decoders. Applying $\mathcal{L}_{\mathrm{sem}}$ without $\mathcal{L}_{\mathrm{align}}$ provides no improvement over the CPS-only model, as it only constrains the adjustment vectors without establishing visual--text alignment. In contrast, using $\mathcal{L}_{\mathrm{align}}$ without $\mathcal{L}_{\mathrm{sem}}$ degrades performance, suggesting that unconstrained textual prior adjustment may cause excessive deviation from the original category semantics. Combining $\mathcal{L}_{\mathrm{cps}}$, $\mathcal{L}_{\mathrm{align}}$, and $\mathcal{L}_{\mathrm{sem}}$ achieves the best results, demonstrating that discriminative alignment and semantic preservation are complementary for effective textual prior calibration.

\begin{figure}[t!]
    \centering
    \includegraphics[width=\columnwidth]{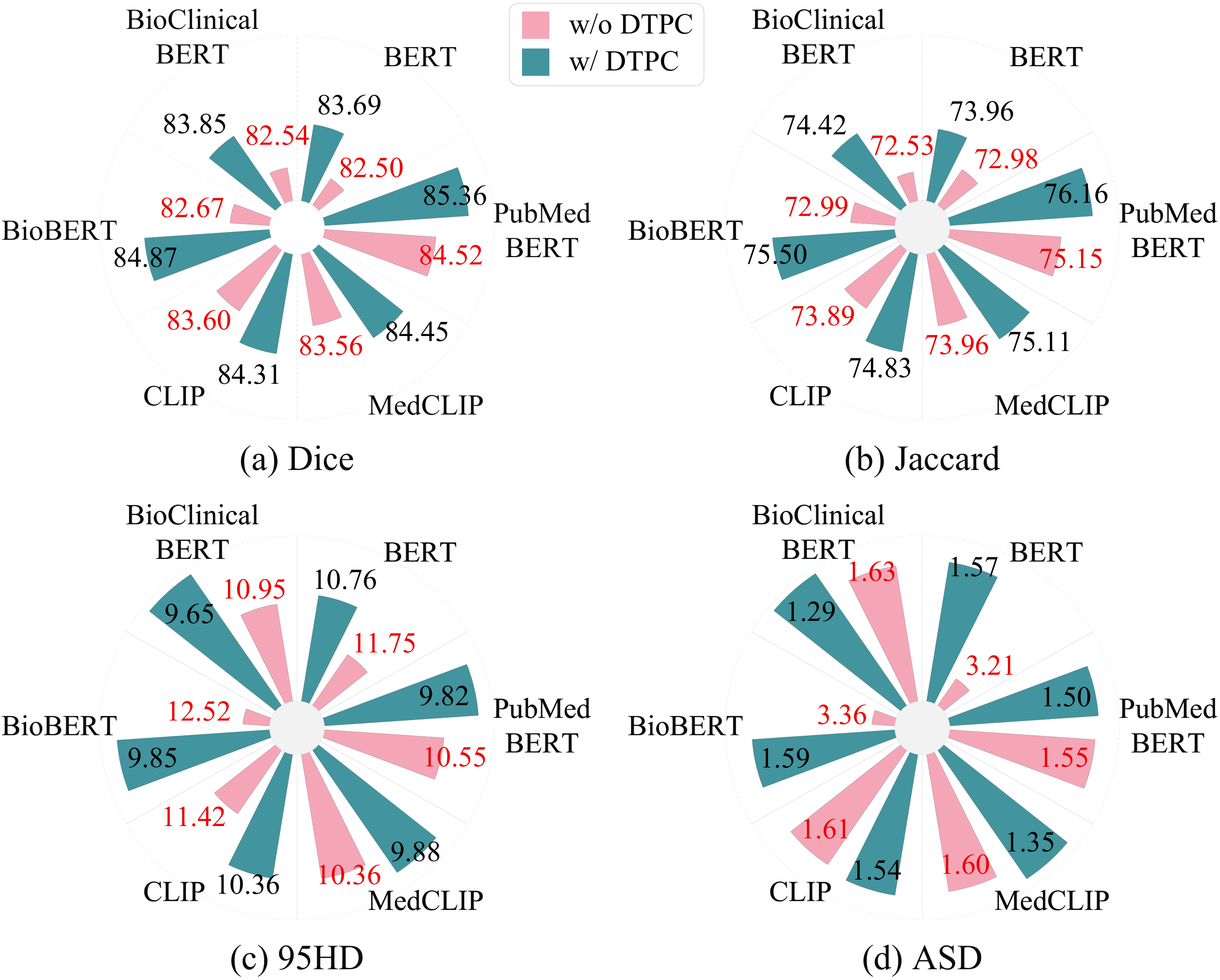}
    \caption{Performance comparison of PRISM with and without DTPC across different text encoders.}
    \label{cross_text_encoder}
\end{figure}

\paragraph{Ablation on Prompt Templates.}
We evaluate PRISM with several fixed prompts and a CoOp-style~\cite{zhou2022learning} learnable prompt. As shown in Table~\ref{tab:prompt_sensitivity}, most prompt settings achieve competitive performance. The learnable prompt performs best on Dice and Jaccard, while the default prompt achieves the best 95HD and ASD.

\newsavebox{\promptTableBox}
\begin{table}[t!]
\centering
\footnotesize
\setlength{\tabcolsep}{6pt}

\sbox{\promptTableBox}{%
\begin{tabular}{l|cccc}
\toprule
\textbf{Prompt Template}
& \textbf{Dice$\uparrow$}
& \textbf{Jaccard$\uparrow$}
& \textbf{95HD$\downarrow$}
& \textbf{ASD$\downarrow$} \\
\midrule
P1
& 84.84
& 75.43
& 9.926
& 1.591 \\

P2
& 84.26
& 74.77
& 10.40
& 1.556 \\

P3
& 83.28
& 73.92
& 12.06
& 3.110 \\

P4
& 84.72
& 75.23
& 10.40
& 1.543 \\

Learnable
& \textbf{85.56}
& \textbf{76.17}
& \underline{9.893}
& \underline{1.538} \\
\midrule
Ours
& \underline{85.36}
& \underline{76.16}
& \textbf{9.820}
& \textbf{1.495} \\
\bottomrule
\end{tabular}%
}

\makebox[\columnwidth][c]{%
\usebox{\promptTableBox}%
}

\par\vspace{2pt}
\noindent
\makebox[\columnwidth][c]{%
\parbox[t]{\wd\promptTableBox}{%
\footnotesize
\raggedright
\textit{Prompt templates.}
\textbf{P1--P3:} ``A pixel of [class].'',
``An image of [class].'', and ``A photo of [class].'',
respectively, where [class] is brain tumor or background.
\textbf{P4:} ``Brain tumor.'' and ``Background.''
\textbf{Learnable:} A CoOp-style learnable prompt.
\textbf{Ours:} ``The foreground target is brain tumor tissue.''
and ``The background is normal brain tissue and non-tumor structures.''
}%
}
\caption{Prompt sensitivity analysis of PRISM on BraTS2019 under the 10\% labeled setting.}
\label{tab:prompt_sensitivity}
\end{table}

\begin{table}[t!]
\centering
\footnotesize
\setlength{\tabcolsep}{6pt}
\begin{tabular}{l|cccc}
\toprule
\textbf{Method}
& \textbf{Dice$\uparrow$}
& \textbf{Jaccard$\uparrow$}
& \textbf{95HD$\downarrow$}
& \textbf{ASD$\downarrow$} \\
\midrule
Visual-only DTPC
& 82.75 & 73.26 & 12.112 & 3.164 \\
Ortho-prior DTPC
& 83.32 & 73.96 & 11.810 & 3.142 \\
Learnable Proto.
& \underline{84.96} & 75.36 & 10.068 & \underline{1.569} \\
Visual-cond. Proto.
& 84.85 & \underline{75.43} & \underline{10.006} & 1.585 \\
\midrule
DTPC (ours)
& \textbf{85.36} & \textbf{76.16} & \textbf{9.820} & \textbf{1.495} \\
\bottomrule
\end{tabular}%
\caption{Effect of text priors in DTPC on BraTS2019 under the 10\% labeled setting.}
\label{tab:dtpc_attribution_ablation}
\end{table}

\begin{figure}[t!]
    \centering
    \includegraphics[width=\columnwidth]{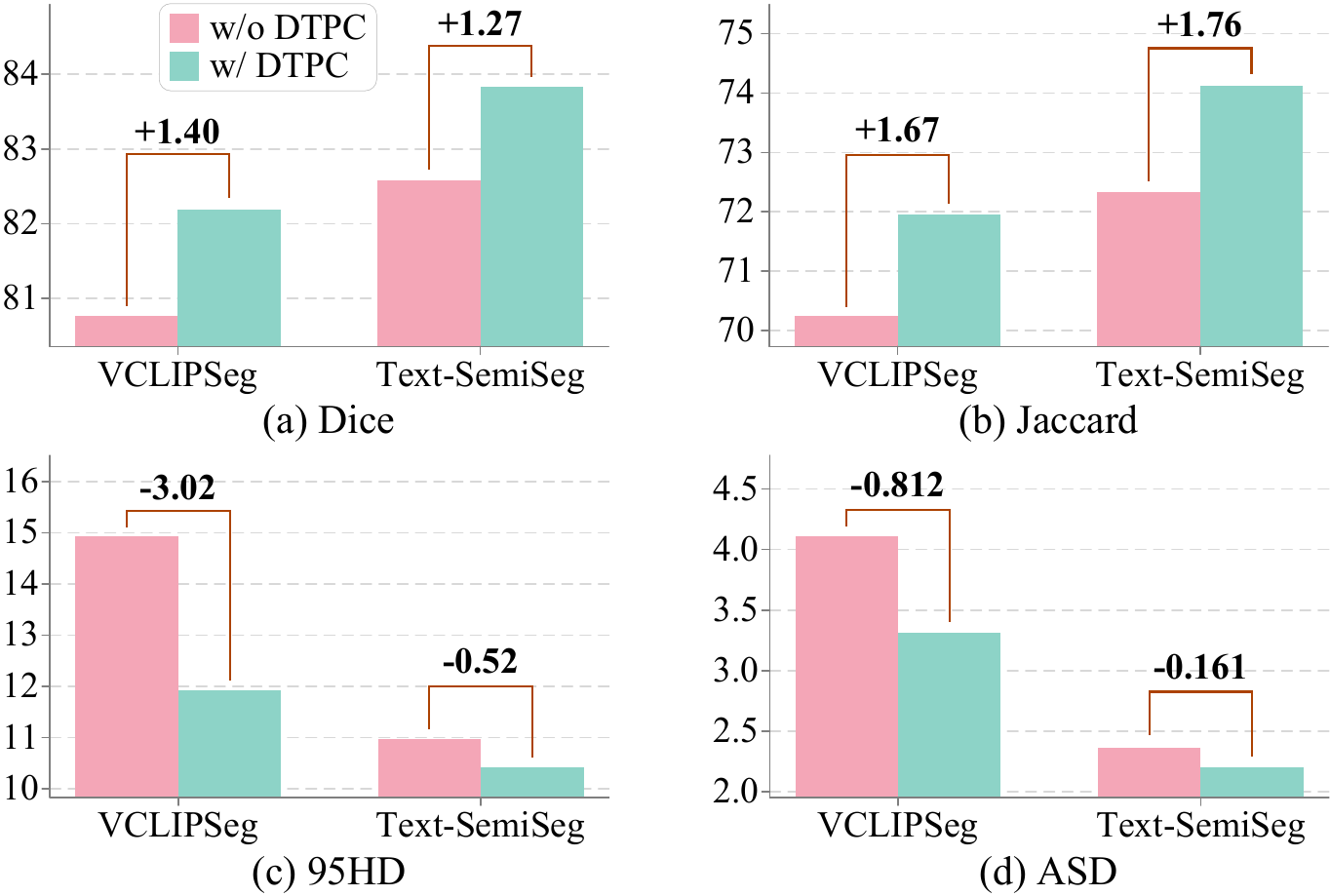}
    \caption{Performance improvements achieved by integrating DTPC into two existing text-guided SSMIS methods on BraTS2019 under the 10\% labeled setting.}
    \label{vclip_textsemi_add_textcorrect}
\end{figure}

\begin{table}[t]
\centering
\small
\setlength{\tabcolsep}{3pt}
\begin{tabular}{lccccc}
\toprule
\textbf{Method} &
\textbf{Labeled} &
\textbf{Dice$\uparrow$} &
\textbf{Jaccard$\uparrow$} &
\textbf{95HD$\downarrow$} &
\textbf{ASD$\downarrow$} \\
\midrule
w/o DTPC
& 25\% & 73.22 & 57.75 & 13.44 & 2.90 \\
w/ DTPC
& 25\% & \textbf{76.10} & \textbf{61.42}
& \textbf{10.19} & \textbf{2.20} \\
\bottomrule
\end{tabular}
\caption{Evaluation of DTPC on the Oxford-IIIT Pet dataset.}
\label{tab:pet_generalization}
\end{table}

\subsection{Additional Empirical  Analysis}

\paragraph{Contribution of Textual Semantics to DTPC.}
Table~\ref{tab:dtpc_attribution_ablation} examines whether DTPC benefits from textual-prior calibration rather than merely learning visually adaptive prototypes.
\textit{Visual-only DTPC} removes the textual priors, while \textit{Ortho-prior DTPC} replaces textual embeddings with fixed orthogonal vectors. 
\textit{Learnable Proto.} removes the text encoder and learns global foreground and background prototypes, while \textit{Visual-cond. Proto.} further makes these non-textual prototypes sample-adaptive using visual residuals.
The results show that removing textual priors or replacing them with non-semantic alternatives leads to consistent performance degradation. 
To further isolate the contribution of textual semantics,
we conduct a separate five-seed comparison under matched
visual adaptation and alignment settings. PRISM achieves
higher Dice than Visual-cond. Proto. (85.40 $\pm$ 0.33
vs. 84.55 $\pm$ 0.41), with paired Wilcoxon tests
indicating significant improvements across all four
metrics ($p \leq 0.05$).

\paragraph{Generalizability of DTPC.}
We evaluate the generalizability of DTPC across text encoders and text-guided SSMIS methods. As shown in Fig.~\ref{cross_text_encoder}, DTPC yields performance gains across the evaluated encoder settings. We also integrate DTPC into VCLIPSeg~\cite{li2024vclipseg} and Text-SemiSeg~\cite{huang2025text} while keeping their other components unchanged. Fig.~\ref{vclip_textsemi_add_textcorrect} shows that both methods benefit from DTPC. We further evaluate DTPC on the Oxford-IIIT Pet dataset~\cite{parkhi2012cats} with 25\% labeled data. As shown in Table~\ref{tab:pet_generalization}, DTPC improves Dice from 73.22 to 76.10 and reduces 95HD from 13.44 to 10.19, suggesting its potential for natural-image segmentation.

\section{Conclusion}
This paper identifies an important yet overlooked \emph{textual prior ambiguity} issue in text-guided SSMIS and proposes PRISM to address it.
PRISM employs DTPC to calibrate the foreground and background textual priors by leveraging sample-specific visual features to guide prior adjustment and jointly optimizing the adjusted priors with corresponding visual prototypes through discriminative cross-modal alignment.
This calibration is further constrained by a semantic preservation regularizer, which limits the adjustment magnitude to prevent excessive deviation from the original textual semantics.
PRISM achieves the best results on four medical image segmentation datasets. Further analyses demonstrate the effectiveness of DTPC across diverse prompt settings, text encoders, and existing text-guided SSMIS methods.

\twocolumn[
\begin{center}
{\LARGE\bfseries
Are Textual Priors Discriminative Enough for\\
Text-Guided Semi-Supervised Medical Image Segmentation?
\par}

\vspace{1.2em}

{\large\bfseries Supplementary Material\par}

\vspace{1.5em}
\end{center}
]

\setcounter{figure}{9}
\setcounter{table}{6} 

\setcounter{secnumdepth}{0}

\section{Theoretical Analysis and Discussions}

\subsection{Why Small Angular Separation Yields Weakly Discriminative Guidance}
\label{sec:small-angle-theory}

Equation~(2) in the main paper defines the angular distance between
the two textual priors.
We next establish why a small angle is not merely a geometric
observation, but directly limits the class-discriminative signal that
cosine-based cross-modal alignment can obtain from these priors~\cite{radford2021learning}.  Let
$t_c,t_{\bar c}\in\mathbb{R}^{C_v}$ be the normalized textual priors of
class $c$ and its opposite class $\bar c$, whose angle
$\theta=\arccos(t_c^\top t_{\bar c})\in[0,\pi]$ is defined in Eq.~(2).
For any normalized visual representation $v$, define its
matched-versus-mismatched cosine margin as
\begin{equation}
  m_c(v)
  =\cos(v,t_c)-\cos(v,t_{\bar c})
  =v^\top(t_c-t_{\bar c}).
  \label{eq:cosine-margin-theory}
  \tag{A.1}
\end{equation}

\paragraph{Proposition 1 (Uniform Upper Bound on the Attainable
Cosine Margin).}
For every $v$ with $\lVert v\rVert_2=1$,
\begin{equation}
  \lvert m_c(v)\rvert
  \leq
  \lVert t_c-t_{\bar c}\rVert_2
  =
  \sqrt{2-2\cos\theta}
  =
  2\sin\frac{\theta}{2}.
  \label{eq:margin-upper-bound}
  \tag{A.2}
\end{equation}
Moreover, for $\theta>0$, this bound is tight:
\begin{equation}
  \max_{\lVert v\rVert_2=1}m_c(v)
  =
  2\sin\frac{\theta}{2},
  \label{eq:tight-margin}
  \tag{A.3}
\end{equation}
with equality at
$v=(t_c-t_{\bar c})/\lVert t_c-t_{\bar c}\rVert_2$.

\noindent\textit{Proof.}
By the Cauchy--Schwarz inequality,
\begin{equation}
  \lvert m_c(v)\rvert
  =
  \lvert v^\top(t_c-t_{\bar c})\rvert
  \leq
  \lVert v\rVert_2\lVert t_c-t_{\bar c}\rVert_2.
  \tag{A.4}
\end{equation}
Because both textual priors are normalized,
\begin{equation}
  \lVert t_c-t_{\bar c}\rVert_2^2
  =
  \lVert t_c\rVert_2^2+\lVert t_{\bar c}\rVert_2^2
  -2t_c^\top t_{\bar c}
  =
  2-2\cos\theta.
  \tag{A.5}
\end{equation}
Taking the square root and using
$\sqrt{2-2\cos\theta}=2\sin(\theta/2)$ proves
Eq.~\eqref{eq:margin-upper-bound}.  The stated choice of $v$ attains
equality, which proves Eq.~\eqref{eq:tight-margin}.

This result is uniform over all possible normalized visual
representations.  It therefore does not assume a particular visual
feature distribution: even if the visual encoder places $v$ in the
most favorable direction, the two textual priors cannot produce a
cosine-similarity difference larger than
$2\sin(\theta/2)$.  In particular, as $\theta\rightarrow0$, the largest
attainable matched-versus-mismatched preference also approaches zero;
when $\theta=0$, the two similarity scores are identical for every
$v$.  For scale, $\theta=1.41^\circ$ and $\theta=5^\circ$ yield maximum
unscaled cosine margins of approximately $0.0246$ and $0.0872$,
respectively.  Thus, nearby priors are weakly distinguishable as
alignment targets in the precise sense that they permit only a small
class-conditional score gap.

\paragraph{Corollary 1 (Feasibility and Strength of the
Discriminative Alignment Signal).}
The separation term used in Eq.~(8) of the main paper can be written as
\begin{equation}
  \ell_{\mathrm{sep}}(v,c)
  =
  \big[\gamma-m_c(v)\big]_+,
  \tag{A.6}
\end{equation}
where $[a]_+=\max(0,a)$.  Proposition~1 immediately gives
\begin{equation}
  \ell_{\mathrm{sep}}(v,c)
  \geq
  \left[\gamma-2\sin\frac{\theta}{2}\right]_+.
  \label{eq:hinge-lower-bound}
  \tag{A.7}
\end{equation}
Consequently, if
$\gamma>2\sin(\theta/2)$, no normalized visual representation can
satisfy the desired margin under the given textual priors.  Even when
the constraint is feasible, the magnitude of its class-discriminative
direction is controlled by the same quantity. Here, $\nabla_v$ denotes the ambient Euclidean
gradient with respect to $v$, before accounting
for the normalization operation. The effect of
normalization on the margin gradient is
subsequently characterized in Eq.~(A.9). In the active region
of the hinge loss,
\begin{equation}
  \left\lVert\nabla_v\ell_{\mathrm{sep}}(v,c)\right\rVert_2
  =
  \lVert t_c-t_{\bar c}\rVert_2
  =
  2\sin\frac{\theta}{2}.
  \label{eq:gradient-bound}
  \tag{A.8}
\end{equation}
If $v=u/\lVert u\rVert_2$ is obtained by normalizing an underlying
visual feature $u$, then
\begin{equation}
  \left\lVert\nabla_u m_c(v)\right\rVert_2
  =
  \left\lVert
  \frac{(I-vv^\top)(t_c-t_{\bar c})}{\lVert u\rVert_2}
  \right\rVert_2
  \leq
  \frac{2\sin(\theta/2)}{\lVert u\rVert_2}.
  \label{eq:feature-gradient-bound}
  \tag{A.9}
\end{equation}
Hence, a small textual angle not only caps the achievable cosine
margin, but also makes the foreground-versus-background component of
the raw alignment gradient small before optimizer rescaling.  This
formalizes the sense in which the textual branch supplies weak
class-differential guidance.

\paragraph{Proposition 2 (Conditional Propagation to Visual
Separation).}
Let $v_{\mathrm{fg}}$ and $v_{\mathrm{bg}}$ be normalized visual
prototypes, and denote their alignment errors by
\begin{equation}
  \varepsilon_c=\lVert v_c-t_c\rVert_2,
  \qquad c\in\{\mathrm{fg},\mathrm{bg}\}.
  \tag{A.10}
\end{equation}
The triangle inequality gives
\begin{equation}
  \lVert v_{\mathrm{fg}}-v_{\mathrm{bg}}\rVert_2
  \leq
  \varepsilon_{\mathrm{fg}}
  +2\sin\frac{\theta}{2}
  +\varepsilon_{\mathrm{bg}}.
  \label{eq:visual-separation-bound}
  \tag{A.11}
\end{equation}
Equivalently, if
$\alpha_c=\arccos(v_c^\top t_c)$ is the angular alignment error, the
triangle inequality for angular distance on the unit sphere yields
\begin{equation}
  \angle(v_{\mathrm{fg}},v_{\mathrm{bg}})
  \leq
  \alpha_{\mathrm{fg}}+\theta+\alpha_{\mathrm{bg}}.
  \label{eq:angular-visual-bound}
  \tag{A.12}
\end{equation}
Therefore, when cross-modal alignment successfully places both visual
prototypes near their corresponding anchors, close textual anchors
also upper-bound their resulting visual separation.  Under perfect
alignment, the visual prototypes inherit exactly the textual angle
$\theta$.  This provides a concrete mechanism by which insufficiently
separated priors may steer foreground and background visual features
toward similar semantic directions.

The above results characterize the discriminative information
provided by the textual guidance itself.  Two non-identical priors can
still define a binary decision boundary, and auxiliary segmentation
losses or a learned projection may partially compensate for weak
textual guidance.  However, the projection head is already included
in the definition of $t_c$ in Eq.~(1) of the main paper; thus, whenever the measured
post-projection angle remains small, Proposition~1 applies regardless
of the learned visual geometry.  Our claim is consequently not that a
small angle must reduce the final segmentation accuracy, but the more
precise statement supported by Eqs.~\eqref{eq:margin-upper-bound}--%
\eqref{eq:angular-visual-bound}: a small foreground--background
textual angle limits the attainable cosine margin and class-differential
alignment signal, and can therefore provide ambiguous guidance for
learning separable visual representations.

\subsection{Controlled Evidence of Propagation to Visual Representation Learning}
\label{sec:controlled-angle-propagation}

The co-occurrence of nearby textual priors and mixed visual features
in Fig.~4 of the main paper is consistent with textual ambiguity
propagating through cross-modal alignment, but visualization alone does not identify the
direction of causality.  
We therefore complement the geometric analysis
in the preceding subsection with a controlled
intervention on textual-prior geometry.
The resulting evidence
separates two questions: whether textual-prior geometry has a controlled, non-negligible effect on the learned visual model, and whether merely enlarging a
single global angle is sufficient to explain the gains of PRISM.

\paragraph{How Textual Geometry Enters Visual Learning.}
Let $v_{i,c}(\omega)$ denote the normalized visual prototype produced
by an encoder with parameters $\omega$, and define
$d=t_c-t_{\bar c}$.  When the hinge term in the discriminative
alignment objective is active, its gradient with respect to the visual
parameters is
\begin{equation}
  \nabla_{\omega}\ell_{\mathrm{sep}}(v_{i,c},c)
  =
  -J_{i,c}(\omega)^\top d,
  \quad
  J_{i,c}(\omega)
  =
  \frac{\partial v_{i,c}(\omega)}{\partial\omega}.
  \label{eq:text-to-visual-gradient}
  \tag{A.13}
\end{equation}
Thus, the textual difference vector is explicitly propagated into
the visual encoder by back-propagation rather than being used only for
post-hoc scoring.  Its magnitude is determined by the prior angle:
\begin{equation}
  \lVert d\rVert_2
  =
  2\sin\frac{\theta}{2},
  \qquad
  \left\lVert
  \nabla_{\omega}\ell_{\mathrm{sep}}
  \right\rVert_2
  \leq
  2\lVert J_{i,c}(\omega)\rVert_2\sin\frac{\theta}{2}.
  \label{eq:encoder-gradient-angle-bound}
  \tag{A.14}
\end{equation}
Consequently, changing $\theta$ changes the magnitude and, depending
on how the priors are adjusted, the direction of the class-specific
gradient applied to the visual representation.  Moreover, as
established in Eq.~\eqref{eq:visual-separation-bound}, if
$\varepsilon_c=\lVert v_c-t_c\rVert_2$ denotes the cross-modal
alignment error, then
\begin{equation}
  \lVert v_{\mathrm{fg}}-v_{\mathrm{bg}}\rVert_2
  \leq
  \varepsilon_{\mathrm{fg}}
  +2\sin\frac{\theta}{2}
  +\varepsilon_{\mathrm{bg}}.
  \label{eq:propagation-visual-bound}
  \tag{A.15}
\end{equation}
Hence, when the alignment errors are small, nearby textual anchors
also constrain the separation attainable by the corresponding visual
prototypes.  Equations~\eqref{eq:text-to-visual-gradient} and
\eqref{eq:propagation-visual-bound} provide the optimization and
geometric mechanisms, respectively, through which textual-prior
geometry can affect visual representation learning.

\paragraph{Controlled Global-Angle Intervention.}
To test whether this mechanism has a non-negligible effect in the
trained model, we construct \textsc{GlobalAngleOnly}.  This baseline
removes the visual-evidence-guided adjustment head and uses one pair
of global textual priors shared by all samples.  The two priors are
directly optimized toward a prescribed angle
$\theta_{\mathrm{target}}$, while the discriminative alignment
objective is retained.  The adjustment-magnitude regularizer is
omitted because this baseline contains no sample-specific adjustment
vectors.  All GlobalAngleOnly variants use the same training and
evaluation protocol; only $\theta_{\mathrm{target}}$ is changed.
Therefore, comparisons among its three variants provide controlled intervention-based evidence on prior geometry rather than a correlation measured
after training.

\begin{table}[t]
\centering
\footnotesize
\setlength{\tabcolsep}{10pt}
\begin{tabular}{c|cccc}
\toprule
$\boldsymbol{\theta_{\mathrm{target}}}$
& \textbf{Dice}$\uparrow$
& \textbf{Jaccard}$\uparrow$
& \textbf{95HD}$\downarrow$
& \textbf{ASD}$\downarrow$ \\
\midrule
$90^\circ$  & 83.83 & 74.23 & 10.54 & \underline{1.606} \\
$105^\circ$ & \underline{85.08} & \underline{75.89}
             & \underline{10.18} & 1.796 \\
$120^\circ$ & 82.52 & 73.07 & 12.47 & 3.224 \\
\midrule
PRISM & \textbf{85.36} & \textbf{76.16}
      & \textbf{9.820} & \textbf{1.495} \\
\bottomrule
\end{tabular}
\caption{Results of the GlobalAngleOnly ablation under different
target text-prior angles on BraTS2019. The best and second-best results are highlighted in \textbf{bold} and \underline{underlined}, respectively.}
\label{tab:global_angle_only_ablation}
\end{table}

\paragraph{Intervention Results.}
Table~\ref{tab:global_angle_only_ablation} shows that manipulating only
the global prior angle produces substantial and structured changes in
the final segmentation behavior.  Increasing the target from
$90^\circ$ to $105^\circ$ improves Dice by $1.25$ percentage points,
Jaccard by $1.66$ points, and 95HD by $0.36$ voxels, although ASD
increases by $0.190$ voxels.  Increasing it further from
$105^\circ$ to $120^\circ$ degrades all four metrics: Dice and Jaccard
decrease by $2.56$ and $2.82$ points, while 95HD and ASD increase by
$2.29$ and $1.428$ voxels.  The response to an angle intervention is
therefore non-trivial and non-monotonic.  It cannot be explained by a
generic rule that a larger angle is always better; instead, the
textual anchors must be sufficiently separated while remaining
compatible with the image-dependent visual distributions.

This intervention also provides evidence that the effect reaches the
learned visual model.  At evaluation, the text calibration branch and
alignment objective are absent, and predictions are produced only by
the visual encoder and segmentation decoders.  Let
$\omega^*(a)$ denote the visual parameters learned under
$\theta_{\mathrm{target}}=a$ and let
$Q_a(x)=f_{\omega^*(a)}(x)$ be the resulting prediction.  Because
$a$ is manipulated only during training and is not an input to
$f_{\omega^*(a)}$ at evaluation, the observed changes in
$Q_a(x)$ and the four segmentation metrics must be mediated by the
learned visual parameters and their representations:
\begin{equation}
\begin{aligned}
\operatorname{do}(\theta_{\mathrm{target}}=a)
&\longrightarrow
\nabla_{\omega}\mathcal{L}_{\mathrm{align}}
\longrightarrow
\omega^*(a) \\
&\longrightarrow
v_{\omega^*(a)}(x)
\longrightarrow
Q_a(x).
\end{aligned}
\label{eq:angle-causal-path}
\tag{A.16}
\end{equation}
This training-only intervention distinguishes the result from the
purely associative evidence presented in Fig.~4 of the main paper.

\paragraph{Why Angle Enlargement Alone is Insufficient.}
Among the GlobalAngleOnly variants, $105^\circ$ obtains the strongest
Dice, Jaccard, and 95HD, whereas $90^\circ$ obtains the lowest ASD.
PRISM nevertheless improves over the strongest-overlap
GlobalAngleOnly setting at $105^\circ$ on every metric: Dice and
Jaccard increase by $0.28$ and $0.27$ percentage points, and 95HD and
ASD decrease by $0.36$ and $0.301$ voxels, respectively.  Therefore,
PRISM's improvement cannot be attributed solely to increasing the
distance between two global textual anchors.  A fixed global rotation
applies the same geometry to every image and may become incompatible
with sample-dependent foreground and background appearances, as
illustrated by the degradation at $120^\circ$.  In contrast, PRISM
uses visual evidence to adjust the direction and separation of the
priors for each sample, while the adjustment-magnitude regularizer
discourages excessive displacement from the original textual anchors.

Taken together, the gradient pathway, the conditional visual
separation bound, and the controlled angle intervention provide
complementary evidence for the proposed mechanism.  They do not imply
that the textual angle alone determines the final representation or
segmentation accuracy.  Rather, they establish the more precise
claim that textual-prior geometry is transmitted through cross-modal
training to the learned visual model; insufficiently discriminative
priors can therefore bias foreground and background features toward
less distinguishable directions, while effective calibration must
balance prior separation with sample-specific visual compatibility.

\subsection{Theoretical Justification of Semantic Preservation}
\label{sec:semantic-preservation-theory}

The calibrated prior should gain sample-specific visual information
without losing its connection to the original category description.
We formalize this requirement as preservation of the direction and
class preference induced by a fixed textual anchor.  Let
$\bar t_c\in\mathbb{R}^{C_v}$ be the normalized original textual prior
of class $c$, with $\lVert\bar t_c\rVert_2=1$, and keep $\bar t_c$
fixed during calibration. 
Here, $\bar t_c$ denotes a detached copy of the
original post-projection textual prior $t_c$
defined in Eq.~(1) of the main paper.
For sample $i$, we define
\begin{equation}
  \delta_{i,c}=\alpha\eta_{i,c},
  \qquad
  \hat t_{i,c}
  =
  \frac{\bar t_c+\delta_{i,c}}
       {\lVert\bar t_c+\delta_{i,c}\rVert_2},
  \label{eq:fixed-anchor-calibration}
  \tag{A.17}
\end{equation}
where $\bar t_c+\delta_{i,c}\neq0$.  The semantic-preservation
regularizer is
\begin{equation}
\mathcal{L}_{\mathrm{sem}}^{(i)}
=
\sum_{c\in\mathcal{C}}
\lVert\eta_{i,c}\rVert_2^2.
\label{eq:semantic-adjustment-regularizer}
\tag{A.18}
\end{equation}
We next show that this adjustment-magnitude penalty controls an upper
bound on the actual direction drift after normalization.

\paragraph{Proposition 3 (Direction-Drift Control).}
For every sample-class pair satisfying
$\bar t_c+\delta_{i,c}\neq0$,
\begin{equation}
  \lVert\hat t_{i,c}-\bar t_c\rVert_2
  \leq 2\lVert\delta_{i,c}\rVert_2
   =2\alpha\lVert\eta_{i,c}\rVert_2,
  \label{eq:chord-drift-bound}
  \tag{A.19}
\end{equation}
\begin{equation}
  1-\cos(\bar t_c,\hat t_{i,c})
  \leq
  2\alpha^2\lVert\eta_{i,c}\rVert_2^2.
  \label{eq:cosine-drift-bound}
  \tag{A.20}
\end{equation}
For a batch of $B$ samples, averaging the bound
in Eq.~\eqref{eq:cosine-drift-bound} over all
samples and classes yields
\begin{equation}
\begin{aligned}
&\frac{1}{B|\mathcal{C}|}
\sum_{i=1}^{B}\sum_{c\in\mathcal{C}}
\left[1-\cos(\bar t_c,\hat t_{i,c})\right]\\
&\leq
\frac{2\alpha^2}{B|\mathcal{C}|}
\sum_{i=1}^{B}\mathcal{L}_{\mathrm{sem}}^{(i)}.
\end{aligned}
\label{eq:mean-drift-upper-bound}
\tag{A.21}
\end{equation}

\noindent\textit{Proof.}
Let $r=\lVert\bar t_c+\delta_{i,c}\rVert_2$.  Since
$\hat t_{i,c}$ and $\bar t_c+\delta_{i,c}$ have the same direction,
\begin{equation}
    \begin{aligned}
  \lVert\hat t_{i,c}-\bar t_c\rVert_2
  &\leq
  \lVert\hat t_{i,c}-(\bar t_c+\delta_{i,c})\rVert_2
  +\lVert\delta_{i,c}\rVert_2 \\
  &=|1-r|+\lVert\delta_{i,c}\rVert_2.
\end{aligned}
\tag{A.22}
\end{equation}

The reverse triangle inequality gives
$|1-r|\leq\lVert\delta_{i,c}\rVert_2$, proving
Eq.~\eqref{eq:chord-drift-bound}.  Because $\bar t_c$ and
$\hat t_{i,c}$ are unit vectors,
\begin{equation}
  1-\cos(\bar t_c,\hat t_{i,c})
  =
  \frac{1}{2}
  \lVert\hat t_{i,c}-\bar t_c\rVert_2^2,
  \tag{A.23}
\end{equation}
which proves Eq.~\eqref{eq:cosine-drift-bound}.  Averaging this
inequality over $i$ and $c$ yields
Eq.~\eqref{eq:mean-drift-upper-bound}.

Proposition~3 does not assert that
$\lVert\eta_{i,c}\rVert_2^2$ equals semantic drift.  For example, an
adjustment parallel to $\bar t_c$ may have a nonzero magnitude while
causing little or no directional change after normalization.  Rather,
$\mathcal{L}_{\mathrm{sem}}$ is a conservative surrogate that
upper-bounds the drift for every possible adjustment direction.  Since
$\alpha$ is fixed in our experiments, minimizing
$\mathcal{L}_{\mathrm{sem}}$ directly controls the right-hand side of
Eq.~\eqref{eq:mean-drift-upper-bound}; if $\alpha$ is varied, the
effective drift penalty is governed by
$\lambda_{\mathrm{sem}}\alpha^2$.

\paragraph{Corollary 2 (Certified Angular Neighborhood).}
Let
$\rho_{i,c}=\alpha\lVert\eta_{i,c}\rVert_2<1$ and define the angular
drift
\begin{equation}
  \varphi_{i,c}
  =
  \arccos(\bar t_c^\top\hat t_{i,c}).
  \tag{A.24}
\end{equation}
Then
\begin{equation}
  \cos\varphi_{i,c}
  \geq\sqrt{1-\rho_{i,c}^2},
  \qquad
  \varphi_{i,c}
  \leq\arcsin\rho_{i,c}.
  \label{eq:angular-drift-certificate}
  \tag{A.25}
\end{equation}

\noindent\textit{Proof.}
Write $a=\bar t_c^\top\delta_{i,c}$ and
$\rho=\lVert\delta_{i,c}\rVert_2$.  Since $\rho<1$, $1+a>0$, and
\begin{equation}
  \cos^2\varphi_{i,c}
  =
  \frac{(1+a)^2}{1+2a+\rho^2}.
  \tag{A.26}
\end{equation}
The inequality
\begin{equation}
  (1+a)^2-(1-\rho^2)(1+2a+\rho^2)
  =
  (a+\rho^2)^2\geq0
  \tag{A.27}
\end{equation}
implies
$\cos^2\varphi_{i,c}\geq1-\rho^2$, which gives
Eq.~\eqref{eq:angular-drift-certificate}.  Thus, bounding the
adjustment norm confines every calibrated prior to a certified
spherical neighborhood of its original textual anchor.

\paragraph{Corollary 3 (Stability of Semantic Class
Preference).}
For any normalized visual representation $v$, let
\begin{align}
  m(v)
  &=
  v^\top(\bar t_c-\bar t_{\bar c}),\tag{A.28}\\
  \hat m_i(v)
  &=
  v^\top(\hat t_{i,c}-\hat t_{i,\bar c})
  \tag{A.29}
\end{align}
denote the original and calibrated foreground-background textual
preferences.  Proposition~3 yields
\begin{equation}
  |\hat m_i(v)-m(v)|
  \leq
  2\alpha
  \left(
  \lVert\eta_{i,c}\rVert_2
  +\lVert\eta_{i,\bar c}\rVert_2
  \right).
  \label{eq:semantic-margin-stability}
  \tag{A.30}
\end{equation}
Therefore, if
\begin{equation}
  |m(v)|
  >
  2\alpha
  \left(
  \lVert\eta_{i,c}\rVert_2
  +\lVert\eta_{i,\bar c}\rVert_2
  \right),
  \label{eq:semantic-sign-certificate}
  \tag{A.31}
\end{equation}
then $\operatorname{sign}(\hat m_i(v))=\operatorname{sign}(m(v))$.
In other words, when the original textual preference has sufficient
margin, the calibrated priors cannot reverse that preference.  The
regularizer therefore controls not only embedding displacement, but
also the stability of the class-discriminative relation inherited
from the original text anchors.

The same reasoning applies to a broader semantic reference set.  Let
$\{q_k\}_{k=1}^{K}$ be normalized concept embeddings and suppose the
original anchor $\bar t_c$ retrieves its intended concept with margin
\begin{equation}
  \mu_c
  =
  \bar t_c^\top q_c
  -\max_{k\neq c}\bar t_c^\top q_k.
  \tag{A.32}
\end{equation}
Because each concept-similarity score changes by at most
$\lVert\hat t_{i,c}-\bar t_c\rVert_2$, the intended nearest concept is
preserved whenever
\begin{equation}
  \mu_c
  >
  4\alpha\lVert\eta_{i,c}\rVert_2.
  \label{eq:concept-retrieval-certificate}
  \tag{A.33}
\end{equation}
Equation~\eqref{eq:concept-retrieval-certificate} gives an explicit
semantic-neighborhood certificate: a calibrated prior remains
associated with the same textual concept provided that the original
concept margin exceeds its worst-case adjustment-induced drift.

These results clarify the role of
$\mathcal{L}_{\mathrm{sem}}$ in DTPC.  The discriminative alignment
objective encourages sample-specific adaptation, whereas
$\mathcal{L}_{\mathrm{sem}}$ controls a provable upper bound on the
resulting direction, cosine-similarity, and class-preference drift from
the fixed original textual anchors.  We use the term \emph{semantic
preservation} in this operational embedding-space sense: the
regularizer discourages the calibrated prior from leaving the semantic
neighborhood represented by its pretrained textual anchor.  It does
not, by itself, guarantee preservation of every linguistic or clinical
attribute associated with the category.

\subsection{Why Uncalibrated Textual Priors Can Still Improve Segmentation}
\label{sec:useful-but-insufficient-text}

The observation that uncalibrated textual priors improve segmentation does not contradict our motivation. Our claim is not that the original textual priors are uninformative or necessarily detrimental. Rather, they can be semantically informative while remaining insufficiently discriminative for foreground--background separation. Previous text-guided segmentation methods can therefore benefit from pretrained textual knowledge without explicitly calibrating the textual priors~\cite{li2024textmatch,li2024vclipseg,huang2025text,pan2025amvlm}, while still leaving residual ambiguity that can be mitigated by PRISM.

\paragraph{Shared Information and Class-Differential Information.}
Let $t_{\mathrm{fg}}$ and $t_{\mathrm{bg}}$ be normalized foreground and background textual priors with angular separation $\theta$. Define their shared and class-differential components as
\begin{equation}
\mu
=
\frac{t_{\mathrm{fg}}+t_{\mathrm{bg}}}{2},
\qquad
\delta
=
\frac{t_{\mathrm{fg}}-t_{\mathrm{bg}}}{2}.
\label{eq:shared-differential-decomposition}
\tag{A.34}
\end{equation}
Using $y\in\{+1,-1\}$ to denote foreground
and background, respectively, either prior can be written as
\begin{equation}
t_y=\mu+y\delta.
\tag{A.35}
\end{equation}
Because both priors have unit norm,
\begin{equation}
\mu^\top\delta=0,
\qquad
\lVert\mu\rVert_2=\cos\frac{\theta}{2},
\qquad
\lVert\delta\rVert_2=\sin\frac{\theta}{2}.
\label{eq:shared-differential-norms}
\tag{A.36}
\end{equation}
A cosine-based attraction term for a normalized visual prototype $v_y$ can consequently be decomposed as
\begin{equation}
-v_y^\top t_y
=
-v_y^\top\mu
-
yv_y^\top\delta.
\label{eq:alignment-decomposition}
\tag{A.37}
\end{equation}
The first term is associated with the shared textual component, whereas the second term provides class-differential guidance. As $\theta\rightarrow0$, $\lVert\mu\rVert_2\rightarrow1$ but $\lVert\delta\rVert_2\rightarrow0$. Therefore, a small angle selectively weakens the foreground--background differential component; it does not imply that the entire textual representation contains no useful information. In particular, for every $\theta>0$, $\delta$ remains nonzero, and the original textual priors can still provide a weak but useful class-dependent signal.

\begin{figure*}[t]
    \centering
    \includegraphics[width=\textwidth]{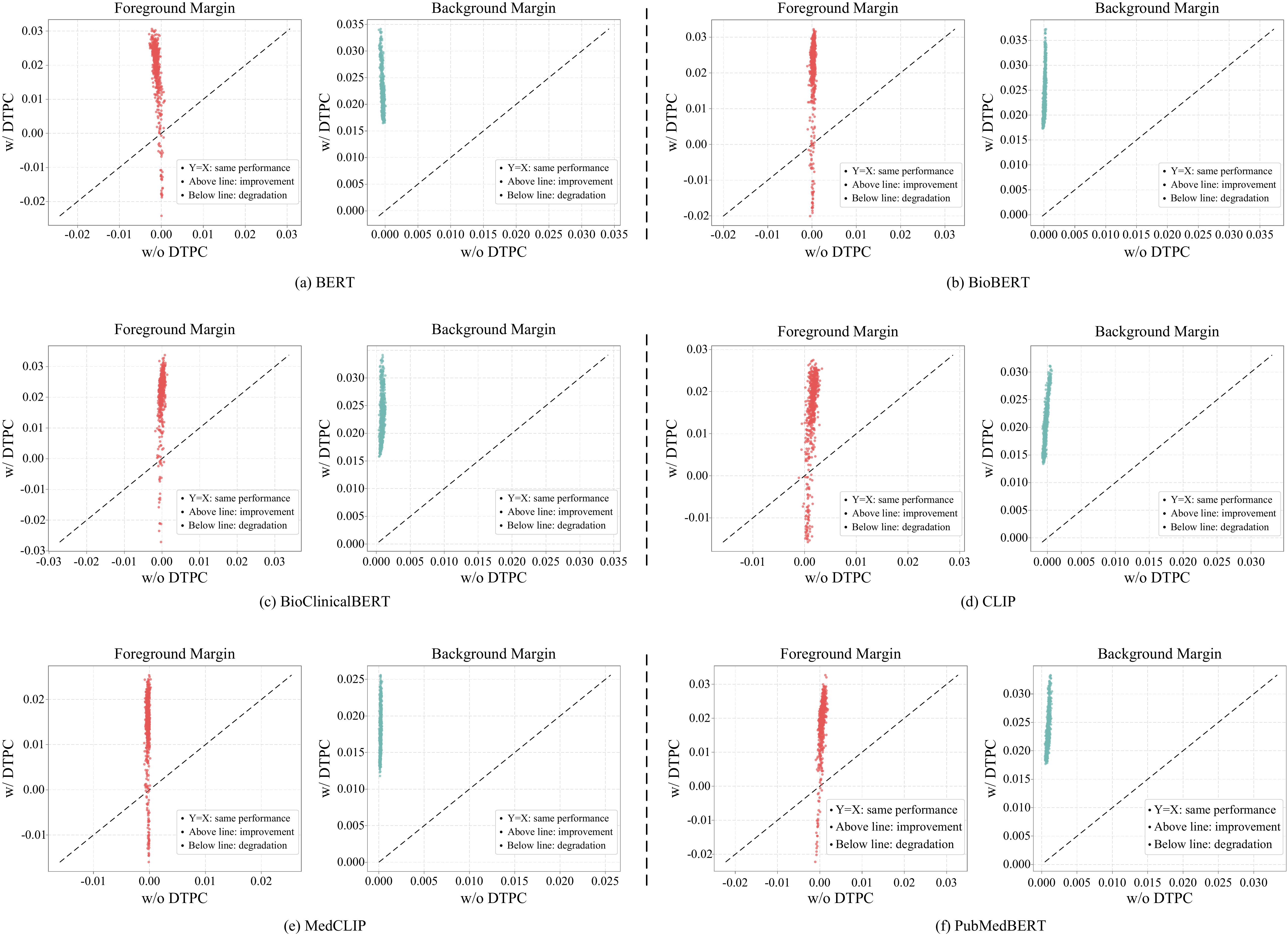}
    \caption{With the original textual priors (w/o DTPC), the margins concentrate near zero, indicating weak distinction between corresponding and non-corresponding priors relative to visual prototypes. DTPC shifts both distributions toward larger positive values, indicating improved textual prior separability.}
    \label{all_encoder_margin}
\end{figure*}

\paragraph{Useful Guidance Does Not Require a Large Margin.}
Let $q_i$ be a normalized direction that separates the foreground and background visual distributions of sample $i$, and let $\phi_i=\angle(q_i,\delta)$. The textual class-differential signal along this desired visual direction is
\begin{equation}
\begin{aligned}
G_i
&=
q_i^\top
\left(t_{\mathrm{fg}}-t_{\mathrm{bg}}\right) \\
&=
2q_i^\top\delta
=
2\sin\frac{\theta}{2}\cos\phi_i.
\end{aligned}
\label{eq:useful-text-signal}
\tag{A.38}
\end{equation}
Whenever $\cos\phi_i>0$, the textual signal is oriented consistently with the desired visual separation and can therefore be beneficial relative to using no text. Nevertheless,
\begin{equation}
|G_i|
\leq
2\sin\frac{\theta}{2},
\label{eq:useful-signal-upper-bound}
\tag{A.39}
\end{equation}
so a small $\theta$ still places a strict upper bound on the strength of that beneficial signal. Thus, positive utility and weak discriminability can hold simultaneously: the prior can point approximately in the correct direction while providing only a small class-separation margin.

This distinction also explains the purpose of sample-specific calibration. For calibrated priors, the corresponding signal becomes
\begin{equation}
\hat G_i
=
2\sin\frac{\hat\theta_i}{2}\cos\hat\phi_i,
\label{eq:calibrated-useful-signal}
\tag{A.40}
\end{equation}
where $\hat\theta_i$ is the calibrated foreground--background angle and $\hat\phi_i$ measures the compatibility between the calibrated differential direction and the visual distribution of sample $i$. PRISM does not merely enlarge $\hat\theta_i$; it uses sample-specific visual evidence to adjust both the magnitude and direction of the differential signal. Semantic preservation regularization simultaneously prevents this adjustment from discarding the useful information already contained in the original textual priors.

\paragraph{Optimization Perspective.}
The same conclusion can be expressed in terms of gradient compatibility. Let
\begin{equation}
g_{\mathrm{seg}}
=
\nabla_\omega\mathcal{L}_{\mathrm{seg}},
\quad
g_{\mathrm{text}}
=
\nabla_\omega\mathcal{L}_{\mathrm{text}}
\tag{A.41}
\end{equation}
denote the segmentation and text-guidance gradients applied to the visual parameters $\omega$. Consider a segmentation-only update and an update augmented with textual guidance:
\begin{equation}
\begin{aligned}
\omega_{\mathrm{seg}}^{+}
&=
\omega-\tau g_{\mathrm{seg}},\\
\omega_{\mathrm{text}}^{+}
&=
\omega-\tau
\left(
g_{\mathrm{seg}}
+\lambda g_{\mathrm{text}}
\right).
\end{aligned}
\tag{A.42}
\end{equation}
Let $\tau$ denote the learning rate. A first-order expansion gives
\begin{equation}
\begin{aligned}
&\mathcal{L}_{\mathrm{seg}}
\left(\omega_{\mathrm{text}}^{+}\right)
-\mathcal{L}_{\mathrm{seg}}
\left(\omega_{\mathrm{seg}}^{+}\right)\\
&=
-\tau\lambda\,
g_{\mathrm{seg}}^{\top}g_{\mathrm{text}}
+O\!\left(\tau^2\right).
\end{aligned}
\tag{A.43}
\label{eq:text-gradient-benefit}
\end{equation}
Consequently, even a weak textual gradient can improve segmentation whenever it has a positive projection onto the segmentation gradient. A small foreground--background angle limits the magnitude of the class-differential textual gradient, but it does not force this projection to be zero or negative. Calibration is therefore intended to strengthen the useful class-differential component and improve its compatibility with sample-specific visual evidence, rather than to create semantic information from an otherwise useless prior.

\paragraph{Consistency with the Component Ablation.}
The component ablation in Table~5 of the main paper exhibits
the expected nested behavior. Relative to the visual-only model,
introducing the original textual priors without DTPC improves
Dice from 82.88\% to 84.52\% and Jaccard from 73.64\% to
75.15\%, while reducing 95HD from 11.86 to 10.55 voxels and
ASD from 2.876 to 1.550 voxels. This confirms that the original
textual priors contain useful semantic and class-related information.

Applying DTPC further improves Dice and Jaccard to 85.36\%
and 76.16\%, respectively, and reduces 95HD and ASD to
9.820 and 1.495 voxels. Therefore, the ablation supports two
distinct conclusions:
\begin{enumerate}
    \item The uncalibrated textual priors are informative relative
    to using no text.
    \item Their guidance remains suboptimal relative to visually
    calibrated, sample-specific priors.
\end{enumerate}
The first conclusion does not invalidate the second. Instead,
the incremental improvement from the visual-only model to the
uncalibrated-text model and then to PRISM is precisely the
behavior expected when the original priors are useful but
insufficiently discriminative.

Together with the margin distributions and visual-representation
analyses, these results characterize the problem as
\emph{residual textual-prior ambiguity}, rather than complete
textual-prior failure. PRISM should therefore be understood as
refining semantically meaningful but weakly discriminative global
priors into more discriminative and visually compatible
sample-specific guidance.
    
\section{Additional Experimental Results}

\subsection{Discriminative Margin Analysis Across Text Encoders}
To assess whether the discriminative margin improvements observed with PubMedBERT~\cite{gu2021domain} generalize across text encoders, we extend the analysis to BERT~\cite{devlin2019bert}, BioBERT~\cite{lee2020biobert}, BioClinicalBERT~\cite{alsentzer2019publicly}, CLIP~\cite{radford2021learning}, and MedCLIP~\cite{wang2022medclip}. For each encoder, we compare the foreground and background margins obtained with and without DTPC. As shown in Fig.~\ref{all_encoder_margin}, DTPC increases the foreground margin for most samples and the background margin for all samples across the evaluated encoders, shifting the margins toward larger positive values. This indicates that, after DTPC, visual prototypes more clearly distinguish their corresponding textual priors from the non-corresponding ones. These consistent trends across both general-domain and medical-domain encoders support the generalization capability of DTPC across diverse text encoders.

\subsection{Effect of Visual-Evidence-Guided Textual Prior Adjustment Strength $\boldsymbol{\alpha}$}
The adjustment strength $\alpha$ scales the visual adjustment vectors and thus controls how strongly sample-specific visual evidence modifies the original textual priors. As shown in Table~\ref{tab:alpha_sensitivity}, an overly small $\alpha$ provides insufficient sample-specific adaptation, whereas an overly large value may cause excessive deviation from the original textual semantics. Setting $\alpha=0.08$ achieves the best overall performance, with a Dice score of 85.36\%, a Jaccard score of 76.16\%, an 95HD of 9.820 voxels, and an ASD of 1.495 voxels. These results indicate that a moderate adjustment strength effectively balances visual adaptation and semantic preservation.

\begin{table}[t]
\centering
\footnotesize
\setlength{\tabcolsep}{11pt}
\begin{tabular}{l|cccc}
\toprule
$\boldsymbol{\alpha}$
& \textbf{Dice}$\uparrow$
& \textbf{Jaccard}$\uparrow$
& \textbf{95HD}$\downarrow$
& \textbf{ASD}$\downarrow$ \\
\midrule
0.01 & 84.26 & 74.66 & 10.24 & 1.617 \\
0.02 & 84.09 & 74.57 & 10.34 & 1.593 \\
0.03 & 84.77 & 75.23 & 10.19 & 1.595 \\
0.04 & \underline{85.16} & 75.76 & \underline{9.835} & 1.555 \\
0.05 & 84.75 & 75.43 & 10.12 & 1.540 \\
0.06 & 83.27 & 73.61 & 10.12 & 1.597 \\
0.07 & 83.94 & 74.32 & 10.53 & 1.598 \\
0.08 & \textbf{85.36} & \textbf{76.16} & \textbf{9.820} & \textbf{1.495} \\
0.09 & 84.43 & 75.03 & 10.27 & \underline{1.509} \\
0.10 & 85.09 & \underline{75.94} & 9.982 & 1.586 \\
\bottomrule
\end{tabular}%
\caption{Effect of the visual adjustment strength $\alpha$ on BraTS2019 under the 10\% labeled setting.}
\label{tab:alpha_sensitivity}
\end{table}

\subsection{Effect of Discriminative Cross-Modal Alignment Weight $\boldsymbol{\lambda_s}$}
Within DTPC, $\lambda_s$ controls the contribution of the discriminative cross-modal alignment loss for labeled and unlabeled samples. This loss jointly refines the adjusted textual priors and visual prototypes by increasing the similarity of corresponding visual--text pairs and enforcing a margin over non-corresponding pairs, so that each visual prototype is more strongly matched to its corresponding textual prior. As shown in Table~\ref{tab:lambda_s_sensitivity}, setting $\lambda_s=0$ removes this alignment objective and results in lower overlap accuracy and substantially worse boundary metrics. Moderate weights generally perform better: $\lambda_s=0.01$ achieves the highest Dice and Jaccard scores, while $\lambda_s=0.001$ and $0.02$ obtain the best ASD and 95HD, respectively. In contrast, overly large weights, such as $0.5$ and $1.0$, degrade all metrics, suggesting that excessive cross-modal constraints may interfere with the segmentation objectives and semantic preservation. We therefore set $\lambda_s=0.01$, which provides the best overall performance.

\begin{table}[t]
\centering
\footnotesize
\setlength{\tabcolsep}{11pt}
\begin{tabular}{l|cccc}
\toprule
$\boldsymbol{\lambda_s}$
& \textbf{Dice}$\uparrow$
& \textbf{Jaccard}$\uparrow$
& \textbf{95HD}$\downarrow$
& \textbf{ASD}$\downarrow$ \\
\midrule
0
& 82.88 & 73.64 & 11.86 & 2.876 \\

0.001
& \underline{84.82}
& \underline{75.42}
& \underline{9.496}
& \textbf{1.313} \\

0.005
& 82.67 & 73.33 & 12.41 & 3.097 \\

0.01
& \textbf{85.36}
& \textbf{76.16}
& 9.820
& 1.495 \\

0.02
& 84.56
& 75.14
& \textbf{9.425}
& \underline{1.320} \\

0.03
& 84.44 & 74.79 & 10.37 & 1.598 \\

0.04
& 83.04 & 73.81 & 11.89 & 3.065 \\

0.05
& 83.93 & 74.49 & 10.03 & 1.349 \\

0.06
& 84.27 & 74.75 & 10.29 & 1.623 \\

0.07
& 82.93 & 73.20 & 11.04 & 1.576 \\

0.08
& 82.88 & 73.34 & 12.29 & 3.207 \\

0.09
& 84.36 & 74.87 & 10.69 & 1.572 \\

0.10
& 84.15 & 74.66 & 10.29 & 1.586 \\

0.50
& 82.44 & 72.13 & 12.37 & 3.091 \\

1.00
& 82.11 & 72.08 & 12.49 & 3.599 \\
\bottomrule
\end{tabular}%

\caption{Effect of the discriminative cross-modal alignment weight $\lambda_s$ on BraTS2019 under the 10\% labeled setting.}
\label{tab:lambda_s_sensitivity}
\end{table}

\begin{table}[t]
\centering
\footnotesize
\setlength{\tabcolsep}{9pt}
\begin{tabular}{l|cccc}
\toprule
$\boldsymbol{\lambda_{\mathrm{sem}}}$
& \textbf{Dice}$\uparrow$
& \textbf{Jaccard}$\uparrow$
& \textbf{95HD}$\downarrow$
& \textbf{ASD}$\downarrow$ \\
\midrule
0
& 82.69 & 73.22 & 12.14 & 3.112 \\

$1.0 \times 10^{-5}$
& 84.40 & 74.94 & 10.19 & 1.567 \\

$1.0 \times 10^{-4}$
& \textbf{85.36}
& \textbf{76.16}
& \textbf{9.820}
& 1.495 \\

$1.0 \times 10^{-3}$
& 84.63 & \underline{75.35} & 10.97 & \textbf{1.121} \\

$1.0 \times 10^{-2}$
& \underline{84.84} & 75.25 & \underline{10.08} & \underline{1.417} \\

$1.0 \times 10^{-1}$
& 84.00
& 74.61
& 10.80
& 1.639 \\

1
& 84.07 & 74.50 & 10.37 & 1.622 \\
\bottomrule
\end{tabular}%
\caption{Effect of the semantic preservation weight $\lambda_{\mathrm{sem}}$ on BraTS2019 under the 10\% labeled setting.}
\label{tab:lambda_sem_sensitivity}
\end{table}

\subsection{Effect of Semantic Preservation Weight $\boldsymbol{\lambda_{\mathrm{sem}}}$}
The semantic preservation weight $\lambda_{\mathrm{sem}}$ controls the constraint on textual prior adjustment, balancing semantic preservation and sample-specific adaptation. As shown in Table~\ref{tab:lambda_sem_sensitivity}, removing this constraint by setting $\lambda_{\mathrm{sem}}=0$ leads to lower overlap accuracy and worse boundary metrics, suggesting that unconstrained adjustment may cause excessive deviation from the original textual semantics. In contrast, overly large weights may restrict the incorporation of visual evidence and also reduce performance. Among the evaluated settings, $\lambda_{\mathrm{sem}}=10^{-4}$ achieves the best Dice, Jaccard, and 95HD, while maintaining a competitive ASD. Although $\lambda_{\mathrm{sem}}=10^{-3}$ obtains the lowest ASD, it performs worse on the other three metrics. We therefore set $\lambda_{\mathrm{sem}}=10^{-4}$ to provide the best overall balance between semantic preservation and visual adaptation.

\subsection{Effect of Fixed Prompt Templates}
Table~\ref{tab:appendix_prompt_sensitivity} evaluates PRISM with different foreground and background prompt formulations on BraTS2019 under the 10\% labeled setting. The results show non-negligible performance variation across semantic paraphrases, medical-term substitutions, short descriptions, asymmetric foreground--background descriptions, and stress-test prompts. Across S1--S8, Dice ranges from 82.85\% to 85.29\%, indicating that prompt formulation meaningfully affects segmentation performance.

\begin{table}[t]
\centering
\footnotesize
\setlength{\tabcolsep}{6.5pt}
\begin{tabular}{l|cccc}
\toprule
\textbf{Prompt Template}
& \textbf{Dice}$\uparrow$
& \textbf{Jaccard}$\uparrow$
& \textbf{95HD}$\downarrow$
& \textbf{ASD}$\downarrow$ \\
\midrule
S1 & \underline{85.29} & \underline{75.78} & \textbf{9.560} & 1.601 \\
S2 & 85.11 & 75.52 & 10.23 & 1.555 \\
S3 & 83.83 & 74.38 & 11.42 & 2.171 \\
S4 & 84.64 & 75.00 & 10.33 & 1.611 \\
S5 & 83.37 & 73.75 & 11.43 & 2.249 \\
S6 & 82.85 & 73.19 & 11.78 & 2.210 \\
S7 & 83.76 & 74.40 & 11.20 & 2.173 \\
S8 & 85.28 & 75.77 & 10.18 & \underline{1.550} \\
\midrule
Ours & \textbf{85.36} & \textbf{76.16}
     & \underline{9.820} & \textbf{1.495} \\
\bottomrule
\end{tabular}

\vspace{2pt}
\parbox{\columnwidth}{%
\scriptsize
\raggedright
\textit{Prompt templates.}
\textbf{S1:} ``The target region corresponds to brain tumor tissue.'' and
``The non-target region corresponds to normal brain tissue and other non-tumor structures.'' \textbf{S2:} ``The foreground class is glioma-related tumor tissue.'' and
``The background class is non-neoplastic brain tissue and anatomical structures.'' \textbf{S3:} ``Brain tumor tissue.'' and ``Non-tumor brain tissue.'' \textbf{S4:} ``The foreground target is brain tumor tissue.'' and
``The background includes normal brain tissue, cerebrospinal fluid, skull-adjacent regions, and other non-tumor structures.'' \textbf{S5:} ``The foreground target is abnormal intracranial brain tumor tissue.'' and ``Background.'' \textbf{S6:} ``Brain tumor.'' and
``The background is normal brain tissue and non-tumor anatomical structures.'' \textbf{S7:} ``The foreground target is lesion tissue.'' and
``The background is non-lesion tissue.'' \textbf{S8:} ``The foreground target is brain tumor tissue with irregular boundary and heterogeneous appearance.'' and
``The background is normal brain tissue and non-tumor structures.'' \textbf{Ours:} ``The foreground target is brain tumor tissue.'' and
``The background is normal brain tissue and non-tumor structures.''
}

\caption{Effect of different fixed prompt templates on PRISM using BraTS2019 under the 10\% labeled setting. The best and second-best results are highlighted in \textbf{bold} and \underline{underlined}, respectively.}
\label{tab:appendix_prompt_sensitivity}
\end{table}

Among the alternative templates, S1 and S8 achieve the strongest results. S1, a semantically equivalent paraphrase of the target and background definitions, obtains 85.29\% Dice and the best 95HD of 9.560. S8 incorporates structural information about irregular tumor boundaries and heterogeneous appearance, achieving 85.28\% Dice and the second-best ASD among the prompt variants. These results suggest that prompts preserving precise foreground--background semantics or introducing compatible anatomical information can provide more effective guidance.

In contrast, S5--S7 yield lower performance. S5 and S6 adopt asymmetric descriptions in which only the foreground or background is described in detail, while S7 replaces the specific tumor concept with the more generic term ``lesion.'' Their Dice scores decrease to 83.37\%, 82.85\%, and 83.76\%, respectively. This indicates that imbalanced or overly generic descriptions may reduce the discriminability of foreground and background textual priors.

The default prompt achieves the best Dice, Jaccard, and ASD, with 85.36\%, 76.16\%, and 1.495, respectively, while obtaining the second-best 95HD. It improves Dice and Jaccard over the strongest alternative prompt S1 by 0.07 and 0.38 percentage points, respectively. Overall, the results confirm that prompt design is an important factor in PRISM, with precise and balanced foreground--background descriptions generally yielding better performance.

\begin{table}[t!]
\centering
\footnotesize
\setlength{\tabcolsep}{6.75pt}
\begin{tabular}{l|cccc}
\toprule
\textbf{Prompt Setting}
& \textbf{Dice}$\uparrow$
& \textbf{Jaccard}$\uparrow$
& \textbf{95HD}$\downarrow$
& \textbf{ASD}$\downarrow$ \\
\midrule
Fixed (Default)
& 85.36
& \underline{76.16}
& \textbf{9.82}
& \textbf{1.495} \\

CoOp (Setting 1)
& \underline{85.56}
& \textbf{76.17}
& \underline{9.89}
& \underline{1.538} \\

CoOp (Setting 2)
& 85.43
& 75.88
& 10.08
& 1.612 \\

CoOp (Setting 3)
& \textbf{85.62}
& 76.06
& 10.16
& 1.552 \\
\bottomrule
\end{tabular}

\vspace{2pt}
\parbox{\linewidth}{%
\scriptsize
\raggedright
\textit{Prompt settings.}
All settings use the same PRISM framework and differ only in prompt construction.
\textbf{Fixed (Default)} uses the hand-crafted foreground and background prompts adopted in PRISM.
\textbf{Setting 1} uses shared learnable context tokens with random initialization.
\textbf{Setting 2} uses shared learnable context tokens initialized with ``a medical image of''.
\textbf{Setting 3} uses separate randomly initialized context tokens for the foreground and background.
For all CoOp settings, $n_{\mathrm{ctx}}=4$.
PubMedBERT is frozen in all settings.
}

\caption{Comparison of fixed and learnable prompt settings within PRISM on BraTS2019 under the 10\% labeled setting. Dice and Jaccard are reported in percentage, while 95HD and ASD are reported in voxels.}
\label{tab:learnable_prompt_ablation}
\end{table}

\begin{table*}[t]
\centering
\footnotesize
\setlength{\tabcolsep}{16pt}
\begin{tabular}{lccc}
\toprule
\textbf{Encoder} & \textbf{Model Name (as used in prior work)} & \textbf{Params (M)} & \textbf{Dimension} \\
\midrule
CLIP~\cite{radford2021learning}         & OpenCLIP ViT-B-32                      & 63 & 512 \\
BERT~\cite{devlin2019bert}              & bert-base-uncased                         & 110 & 768 \\
BioBERT~\cite{lee2020biobert}                & biobert-base-cased-v1.2             & 110 & 768 \\
PubMedBERT~\cite{gu2021domain}             & PubMedBERT (abstracts)                 & 110 & 768 \\
BioClinicalBERT~\cite{alsentzer2019publicly}        & Bio\_ClinicalBERT              & 110 & 768 \\
MedCLIP~\cite{wang2022medclip}                & MedCLIP (ViT-base)                 & 340 & 512 \\
\bottomrule
\end{tabular}
\caption{For clarity, we report the exact checkpoint names, parameter counts for the text branches, and embedding dimensions before projection used in our experiments.}
\label{tab:text_encoders}
\end{table*}

\subsection{Effect of Learnable Prompt Configurations}
We evaluate the effect of different CoOp-based~\cite{zhou2022learning} learnable prompt configurations on PRISM. As shown in Table~\ref{tab:learnable_prompt_ablation}, Setting 3 achieves the highest Dice score of 85.62\%, while Setting 1 obtains the highest Jaccard score of 76.17\%. However, these gains over the default prompts are marginal, and none of the learnable configurations improves the boundary metrics. Setting 2 also underperforms Setting 1, suggesting that initialization with the generic phrase ``a medical image of'' provides limited benefit. Overall, learnable prompt configurations offer only modest improvements in selected overlap metrics, whereas the default prompts achieve more balanced performance.

\begin{figure}[t]
    \centering  
    \includegraphics[width=\columnwidth]{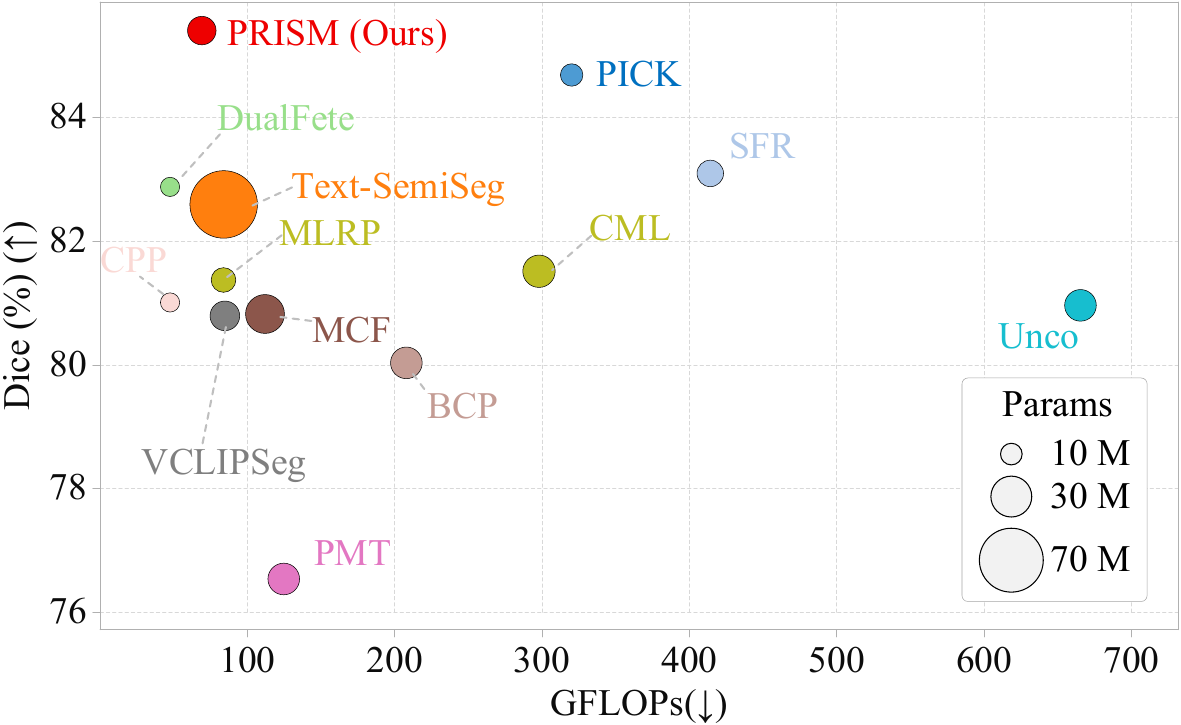}
    \caption{Performance and complexity comparison of different SSMIS methods. The horizontal axis represents computational cost (GFLOPs), the vertical axis denotes segmentation accuracy (Dice), and the bubble size corresponds to the number of parameters (M).}
    \label{computer_report}
\end{figure}

\begin{figure*}[t]
    \centering
    \includegraphics[width=0.66\textwidth]{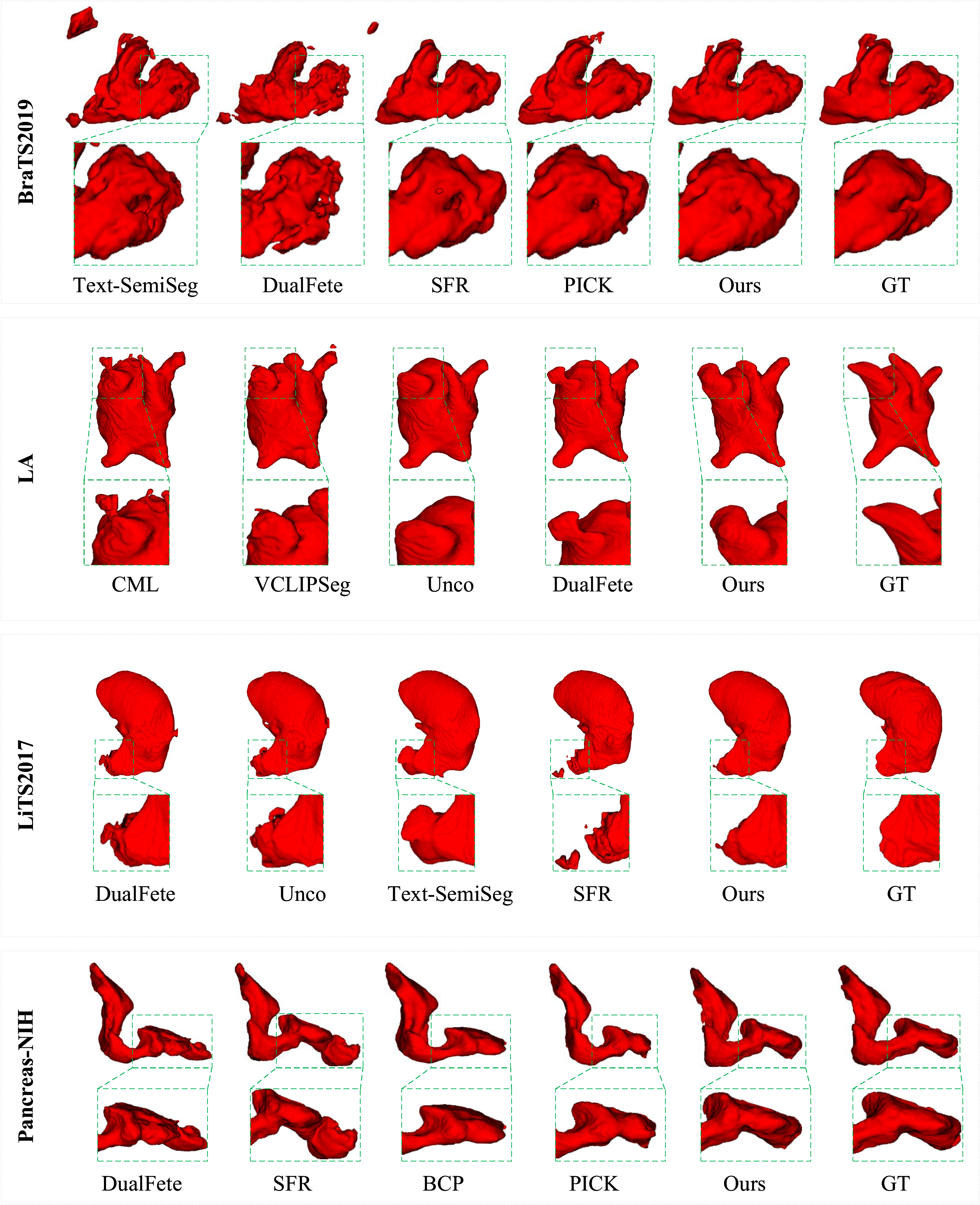}
    \caption{Qualitative comparison of the top five methods ranked by Dice on BraTS2019, LA, LiTS2017, and Pancreas-NIH. Across the four datasets, PRISM generally produces predictions that more closely match the ground truth, showing more complete target regions, and improved preservation of object boundaries and structural continuity.}
    \label{qualitative_all_datasets}
\end{figure*}

\subsection{Trade-off between Performance and Efficiency}
To evaluate the trade-off between segmentation accuracy and model complexity, we compare different methods in terms of Dice score, GFLOPs, and parameter count. GFLOPs are measured for a single forward pass on BraTS2019~\cite{menze2014multimodal,bakas2017advancing,bakas2018identifying} using an input tensor of size $1\times1\times96\times96\times96$ (batch, channel, depth, height, and width). As shown in Fig.~\ref{computer_report}, PRISM achieves the highest Dice score while maintaining relatively low computational cost and a moderate parameter count. This suggests that its performance gain does not simply result from increased model complexity. Although CPP and DualFete require fewer computational resources, their segmentation accuracy is substantially lower than that of PRISM. Several other methods incur higher computational costs without achieving better performance. Overall, PRISM provides a favorable balance among segmentation accuracy, computational cost, and model size.

\subsection{Qualitative Comparison on All Datasets}
Fig.~\ref{qualitative_all_datasets} compares the segmentation results of the top five methods ranked by Dice score on each dataset. Across BraTS2019, LA, LiTS2017, and Pancreas-NIH, PRISM produces target structures that more closely match the ground truth in overall shape and structural completeness. On BraTS2019, PRISM recovers the tumor region with fewer missing or fragmented components. On LA and Pancreas-NIH, it better preserves irregular anatomical shapes and structural continuity. On LiTS2017, PRISM yields a more complete liver structure with improved global shape consistency. These qualitative results agree with the quantitative improvements in overlap- and distance-based metrics, demonstrating the robustness of PRISM across different anatomical targets and imaging modalities.

\section{Additional Implementation Details}

To evaluate the generalization of the proposed DTPC mechanism and examine the performance variation of PRISM across different text encoders, we employ a diverse set of text encoders in our experiments, including CLIP, BERT, BioBERT, PubMedBERT, BioClinicalBERT, and MedCLIP. These models cover general-domain encoders, biomedical language encoders, and medical vision--language encoders. Table~\ref{tab:text_encoders} summarizes their model names, parameter counts, and embedding dimensions. 

\section{Limitations and Future Work}
Despite the consistent improvements of PRISM across datasets, prompt strategies, and text encoders, several limitations remain. First, our evaluation is restricted to the binary foreground--background setting commonly used in prior text-guided semi-supervised medical image segmentation studies~\cite{li2024textmatch,li2024vclipseg,li2024lvit,pan2025dusss,huang2025text,pan2025amvlm}. Second, DTPC derives sample-specific adjustment vectors from globally pooled high-level visual features, which may overlook fine-grained spatial variations, small lesions, and heterogeneous structures. Moreover, visual prototypes for unlabeled samples are estimated from soft predictions and may be affected by unreliable predictions, particularly during early training.

Future work will extend DTPC to multi-class and multi-organ segmentation by calibrating multiple class-specific textual priors and modeling their inter-class relationships. We will also explore multi-scale and region-conditioned visual evidence for more spatially precise prior adjustment, as well as uncertainty-aware prototype estimation and curriculum-based calibration to reduce the influence of noisy unlabeled predictions.

\bibliography{aaai2027}

\end{document}